\documentclass{article} 
\usepackage{iclr2027_conference,times}
\iclrfinalcopy

\definecolor{linkblue}{HTML}{1D4F7A}
\definecolor{citeblue}{HTML}{245D86}
\definecolor{urlteal}{HTML}{17666B}

\usepackage[
    colorlinks=true,
    linkcolor=linkblue,
    citecolor=citeblue,
    urlcolor=urlteal
]{hyperref}
\usepackage{url}

\usepackage{multirow} 
 
\usepackage{wrapfig}
\usepackage{algorithm}
\usepackage{algorithmic}
\usepackage{pifont}

\usepackage{graphicx} 
\usepackage{amsmath} 
\usepackage{amssymb}
\usepackage[table]{xcolor}

\definecolor{DDPMInk}{HTML}{1D4962}
\definecolor{FMJade}{HTML}{1F756B}

\newcommand{\DDPMTag}
{\text{\color{DDPMInk}\small\bfseries \textit{DDPM}}}

\newcommand{\FlowTag}
{\text{\color{FMJade}\small\bfseries \textit{Flow matching}}}

\definecolor{TrainBasedColor}{HTML}{3E5C76}
\definecolor{TrainFreeColor}{HTML}{76546F}

\usepackage{booktabs}
\usepackage{colortbl}
\usepackage{subcaption}
\usepackage{microtype}

\usepackage[capitalize]{cleveref}
\crefname{section}{Sec.}{Secs.}
\Crefname{section}{Section}{Sections}
\Crefname{table}{Table}{Tables}
\crefname{table}{Tab.}{Tabs.}

\usepackage{tikz}
\newcommand*\blackcircledtext[1]{ 
  \scalebox{0.85}{
    \tikz[baseline=(char.base)]{
      \node[shape=circle,fill=black,inner sep=1pt] (char)
        {\textcolor{white}{\small #1}};
    } 
  }
}
 
\usepackage{float} 
\usepackage{hhline}
\usepackage[most]{tcolorbox}

\newtcolorbox{rqbox}{
    enhanced,
    colback=blue!2,
    colframe=blue!45!black,
    boxrule=0.9pt,
    arc=2pt,
    left=8pt,
    right=8pt,
    top=6pt,
    bottom=6pt,
    title=\textit{Key Research Questions},
    fonttitle=\bfseries,
    colbacktitle=blue!8,
    coltitle=blue!45!black
}

\def\ie{\textit{i.e.}}
\def\eg{\textit{e.g.}}

\usepackage[most]{tcolorbox}
\usepackage{fontawesome5}
\usepackage{tabularx}

\definecolor{NoticeBackground}{RGB}{248,246,240}
\definecolor{NoticeBorder}{RGB}{166,132,78}
\definecolor{NoticeText}{RGB}{48,52,55}

\definecolor{Ablation-Ours-Color}{RGB}{232,238,233}
\definecolor{tablegray}{RGB}{246,246,243}
\definecolor{elegantteal}{RGB}{53,95,85}

\newcommand{\greencheck}{\textcolor{elegantteal}{\checkmark}}

\newcolumntype{C}[1]{>{\centering\arraybackslash}m{#1}}

\newtcolorbox{readernotice}{
    enhanced,
    colback=NoticeBackground,
    colframe=NoticeBorder,
    boxrule=0.7pt,
    arc=2mm,
    left=3mm,
    right=3mm,
    top=0.5mm,
    bottom=0.5mm,
    before skip=0pt,
    after skip=0pt
}

\title{DiTCloak: Protecting Facial  Privacy Against Personalized Text-to-Image Diffusion Transformers via Unlearnable Examples}

\author{Xianlong Wang$^{1}$, Shijia Zhou$^{2}$, Zeyu Ye$^{3}$, Hangtao Zhang, \\
\textbf{Li Zeng$^{4}$, Ziqi Zhou$^{5}$, Leo Yu Zhang$^{6}$ \& Xiaohua Jia$^{1}$} \\
$^{1}$Department of Computer Science, City University of Hong Kong \\
$^{2}$Huazhong University of Science and Technology \enspace
$^{3}$Xiangtan University \\
$^{4}$Changsha University of Science and Technology \enspace
$^{5}$Chongqing University \enspace $^{6}$Griffith University \\
\texttt{xianlong.wang@my.cityu.edu.hk}
}

\begin{document}

\maketitle



\begin{figure}[H]
    \centering
    \vspace{-30pt}

    \vspace{6pt}
 
    \includegraphics[
        width=\linewidth,
        keepaspectratio
    ]{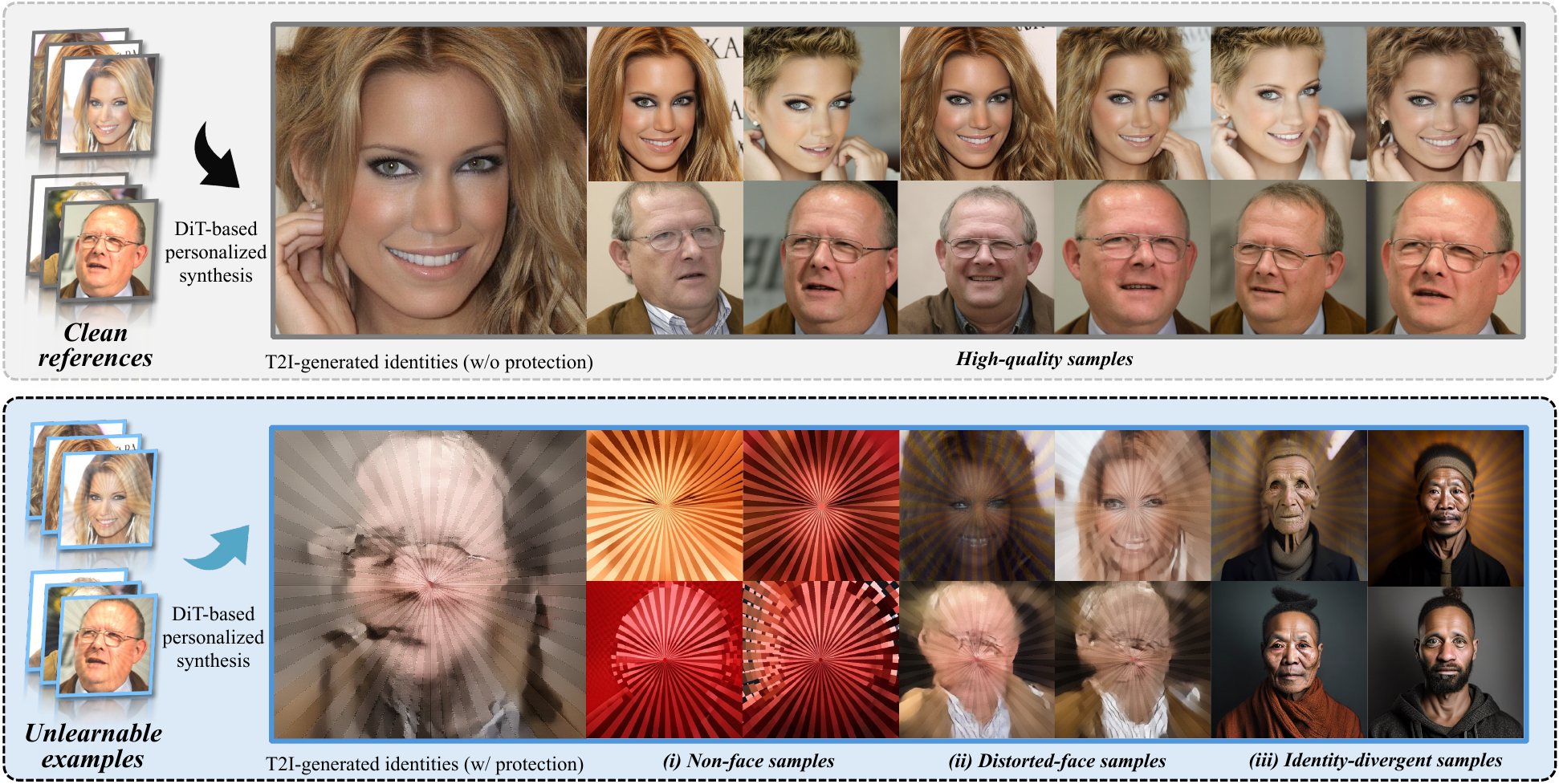}

    \caption{
        \textbf{Visualization of DiT-based personalized synthesis w/ and
        w/o \texttt{DiTCloak} protection.}
        Clean-reference T2I personalization reproduces the source identity
        and compromises user privacy, whereas
        \texttt{DiTCloak} personalization yields non-face,
        distorted-face, or identity-divergent samples.
    }
    \label{fig:teaser}

    \vspace{-6pt}
\end{figure}

\definecolor{linkred}{HTML}{9E2A2B}
\definecolor{MutedBlue}{HTML}{000000}

\begin{abstract}
\textit{Diffusion Transformers} (DiTs) increasingly serve as denoising
backbones for modern \textit{text-to-image} (T2I) models. 
Their adoption in subject personalization, however, enables publicly shared portraits to be learned and reproduced without permission. 
\textit{Unlearnable examples} (UEs) seek to mitigate this by applying 
concealed perturbations before image release. 
Yet prior approaches largely inherit objectives developed for U-Net architectures, leaving Transformer block designs in DiTs
largely unexplored. 
Accordingly, 
we present \texttt{DiTCloak}, which optimizes perturbations at both the latent diffusion
and DiT structural levels. 
At the latent diffusion level, we study how guidance interacts across VAE encoding and diffusion prediction, revealing that guiding both toward a shared target pattern is more effective, thereby motivating our \textit{target-guided dual alignment} objective.  
At the DiT structural level, \textit{token relation anchoring} reshapes
inter-token dependencies according to the target pattern, limiting the learning of 
subject-specific local structure. 
Meanwhile, 
we disrupt multi-head attention within Transformer blocks to impair visual information aggregation in DiTs, forming the \textit{multi-head attention reorientation} objective.  
Together, these objectives are optimized by alternating surrogate adaptation with \textit{projected gradient descent} (PGD). 
Experiments on CelebA-HQ and VGGFace2 across diverse personalization schemes
and DiT architectures demonstrate that \texttt{DiTCloak} outperforms nine
state-of-the-art defenses in protection performance. 
Our 
code is available at
\href{https://github.com/wxldragon/DiTCloak}
{\color{linkred}\ttfamily https://github.com/wxldragon/DiTCloak}.
\end{abstract}

\section{Introduction}
\textit{Diffusion Transformers} (DiTs)~\citep{peebles2023dit} replace convolutional denoisers with Transformer blocks~\citep{vaswani2017attention} over latent image patches and increasingly serve as the backbone of modern \textit{text-to-image} (T2I) diffusion models~\citep{chen2024pixartalpha,stabilityai2024sd35medium,blackforestlabs2026flux2kleinbase4b}.  
Building upon T2I models, personalization schemes~\citep{ruiz2023dreambooth,zhang2025freecus} leverage a small set of reference images to synthesize a specific subject under novel scenes.  
Nevertheless, this capability allows an adversary to exploit publicly released portraits to generate unauthorized content that retains the victim's identity, thereby threatening personal privacy.

To prevent unauthorized personalization from learning identity features,  \textit{unlearnable examples} (UEs)~\citep{huang2021unlearnable,wang2024unlearnable,liu2024metacloak,li2025detecting,wu2025myopia} offer a promising protection by adding  imperceptible perturbations into images before release.  
Despite this, existing UE schemes for  unauthorized DiT-based T2I generation suffer from two limitations: (i) \textit{Insufficient token-relation decorrelation.}   
Prior   approaches~\citep{salman2023raising,vanle2023antidreambooth,zheng2025targeted} typically perturb autoencoder embeddings or denoising outputs, thereby overlooking the relational structures of tokens throughout the DiT hierarchy;  
(ii) \textit{Limited token-attention distortion.} 
Most existing defenses~\citep{wu2025myopia,kim2025blurguard,lee2026targeted} optimize perturbations on intermediate representations or task-specific  objectives within U-Net~\citep{ronneberger2015unet,wang2026image} architectures,  leaving multi-head attention mechanisms in DiT largely intact.

To address this,   we propose \texttt{DiTCloak}, a UE optimization framework  against unauthorized DiT-based personalized T2I synthesis, with demonstrations in~\cref{fig:teaser}. 
Conceptually, our design comprises the \textit{latent diffusion level} targeting the general  T2I framework and the \textit{DiT structural level} addressing the two identified limitations. 
Specifically, within the latent diffusion process, 
we formulate UE optimization for DiTs through two pathways targeting VAE latent encoding and diffusion prediction, respectively. Across these pathways, we observe that guiding UEs toward the target anchor provides more effective protection for DiTs, motivating our \textit{target-guided dual alignment} strategy. 
Meanwhile, at the DiT structural level, 
we propose \textit{token relation anchoring}, which aligns UE token relations with those of the target anchor by minimizing the discrepancy between their token relation matrices. This design limits the learning of subject-specific relations across local regions, thus overcoming the first limitation. 
Additionally, we introduce \textit{multi-head attention reorientation} that steers attention matrices across multiple heads in DiT blocks toward the target anchor, thereby impairing contextual aggregation among latent visual tokens and addressing the second limitation.  
Finally, we combine the above strategies and optimize the UEs using $M$-step \textit{projected gradient descent} (PGD)~\citep{madry2017towards}, with the overall framework illustrated in~\cref{fig:pipeline}. 

Extensive experiments on benchmark datasets CelebA-HQ~\citep{karras2018progressive} and VGGFace2~\citep{cao2018vggface2}, covering diverse personalization schemes and diffusion architectures of DiTs, demonstrate that our proposed \texttt{DiTCloak} consistently outperforms nine \textit{state-of-the-art} (SoTA) T2I protection baselines. 
Our main contributions are summarized as follows: 
\begin{itemize}
    \renewcommand{\labelitemi}{\ding{117}}
    
    \item We identify two limitations of existing protection schemes against personalized DiT-based T2I synthesis: inadequate disruption of   token relations and insufficient intervention in multi-head attention, both of which facilitate the DiT learning of subject representations. 
    
    \item We propose \texttt{DiTCloak}, which combines \textit{target-guided dual alignment}, \textit{token relation anchoring}, and \textit{multi-head attention reorientation} objectives to optimize UEs, thereby 
    suppressing unauthorized subject learning in personalized DiTs.
    
    \item Extensive experiments across three DiT-based T2I backbones, two face datasets, two diffusion architectures, and both training-based and training-free personalization settings demonstrate that \texttt{DiTCloak} consistently outperforms nine SoTA protection baselines.
\end{itemize}

\section{Preliminaries}
\subsection{Problem Formulation}

\noindent\textbf{\underline{Diffusion Transformer (DiT)}}~~\citep{peebles2023dit} represents noisy latents as patch
tokens and models their global interactions through attention. Given an image
$x$ and its condition $\mathbf{c}$, a frozen encoder $\mathcal{E}$ produces
the latent representation $\mathbf{z}_0=\mathcal{E}(x)$. 
The forward
process   constructs $
    \mathbf{z}_t
    =
    \alpha_t\mathbf{z}_0
    +
    \sigma_t\boldsymbol{\epsilon}$.   
DiT converts $\mathbf{z}_t$ into a token sequence and processes it through
$L$ Transformer blocks:
\begin{equation}
\begin{gathered}
    \mathbf{S}_t^0=\mathcal{P}(\mathbf{z}_t),
    \qquad
    \mathbf{S}_t^\ell
    =
    \mathcal{T}_{\boldsymbol{\theta}}^\ell
    \left(\mathbf{S}_t^{\ell-1}\mid t,\mathbf{c}\right),
    \quad \ell=1,\ldots,L
    \\[-2pt]
    f_{\boldsymbol{\theta}}(\mathbf{z}_t,t,\mathbf{c})
    =
    \mathcal{O}_{\boldsymbol{\theta}}(\mathbf{S}_t^L)
\end{gathered}
\end{equation} 
where $\mathcal{P}$ denotes a position-aware patch tokenizer,  
$\mathbf{S}_t^\ell$ denotes the token representations after the
$\ell$-th Transformer block, $\mathcal{T}_{\boldsymbol{\theta}}^\ell$
denotes a Transformer block conditioned on $t$ and $\mathbf{c}$, and 
$\mathcal{O}_{\boldsymbol{\theta}}$ maps the final tokens back to the
latent space, producing the  prediction
$f_{\boldsymbol{\theta}}(\mathbf{z}_t,t,\mathbf{c})$. 
Accordingly, the DiT predictor is typically  trained to predict either the
injected noise under \textit{denoising diffusion probabilistic model} (DDPM)~\citep{ho2020ddpm} or the latent velocity
under flow matching~\citep{lipman2023flowmatching}: 
\begin{equation}
    \mathcal{L}(\boldsymbol{\theta})
    =
    \begin{cases}
    \displaystyle
    \mathbb{E}_{\mathcal{D},t,\boldsymbol{\epsilon}}
    \left\|
    \boldsymbol{\epsilon}_{\boldsymbol{\theta}}
    (\mathbf{z}_t,t,\mathbf{c})
    -
    \boldsymbol{\epsilon}
    \right\|_2^2
    &
    \DDPMTag
    \\[3pt]
    \displaystyle
    \mathbb{E}_{\mathcal{D},t,\boldsymbol{\epsilon}}
    \left\|
    \mathbf{v}_{\boldsymbol{\theta}}
    (\mathbf{z}_t,t,\mathbf{c})
    -
    \dot{\mathbf{z}}_t
    \right\|_2^2
    &
    \FlowTag
    \end{cases}
\end{equation}
where $\boldsymbol{\epsilon}_{\boldsymbol{\theta}}$ denotes the noise
predictor used by DDPM, while $\mathbf{v}_{\boldsymbol{\theta}}$
denotes the velocity field learned by flow matching.
The velocity target is given by
$\dot{\mathbf{z}}_t
=\dot{\alpha}_t\mathbf{z}_0
+\dot{\sigma}_t\boldsymbol{\epsilon}$.
Based on this, 
DiT-based T2I model~\citep{stabilityai2024sd35medium,chen2024pixartalpha,blackforestlabs2026flux2kleinbase4b} specializes the   condition
$\mathbf{c}=\mathcal{E}_{\mathrm{txt}}(\tau)$ as the semantic representation of a text prompt $\tau$, where $\mathcal{E}_{\mathrm{txt}}$ is the text encoder. 
Conditioned on
$\mathbf{c}$, the DiT predictor $f_{\boldsymbol{\theta}}$ transforms
Gaussian noise into a  latent through reverse sampling. The
DiT-based T2I generation is expressed as: 
\begin{equation}
\widehat{\mathbf{z}}_{0}
\sim p_{\boldsymbol{\theta}}(\mathbf{z}_{0}\mid\mathbf{c}),
\qquad
\widehat{\mathbf{x}}
=
\mathcal{G}(\widehat{\mathbf{z}}_{0})
\end{equation}
where $p_{\boldsymbol{\theta}}$ denotes the conditional reverse process
induced by $f_{\boldsymbol{\theta}}$, and $\mathcal{G}$ denotes the
  image decoder.

\noindent\textbf{\underline{Personalization schemes}}~\citep{ruiz2023dreambooth,zhang2025freecus}
incorporate user-provided subject references into a pretrained generator
to preserve identity across novel contexts. 
Let $\mathcal{X}_{s}=\{{x}_{i}\}_{i=1}^{N}$ denote the
reference images of the subject. 
Existing personalization schemes fall into two categories, each
producing a subject-driven diffusion generative model $\mathcal{G}_{s}$  from the pretrained model
$\mathcal{G}_{\boldsymbol{\theta}_{0}}$: 
\begin{equation}
\mathcal{G}_{s} 
=
\begin{cases}
\mathcal{G}_{\boldsymbol{\theta}_{s}^{\star}},
\quad
\boldsymbol{\theta}_{s}^{\star}
=
\underset{
\boldsymbol{\theta}\in\mathcal{A}(\boldsymbol{\theta}_{0})
}{
\operatorname{arg\,min}
}
\mathbb{E}_{i,t,\boldsymbol{\epsilon}}
\left[
\left\|
f_{\boldsymbol{\theta}}
\bigl( \mathbf{z}_{i,t}^{s},
t,
\mathbf{c}_{i}
\bigr)
-
\mathbf{y}_{i,t}^{s}
\right\|_{2}^{2}
\right]
&
\textcolor{TrainBasedColor}
{\text{\small\bfseries \textit{Training-based}}}
\\[2mm]
\mathcal{G}_{\boldsymbol{\theta}_{0}}
\bigl(\mathcal{R}_{s}\bigr),
\quad
\mathcal{R}_{s}
=
\mathcal{R}_{\boldsymbol{\theta}_{0}}
\bigl(\mathcal{X}_{s}\bigr)
&
\textcolor{TrainFreeColor}
{\text{\small\bfseries \textit{Training-free}}}
\end{cases}
\end{equation}
where $\mathcal{A}(\boldsymbol{\theta}_{0})$ specifies the trainable
parameters, $\mathbf{y}_{i,t}^{s}$ denotes the noise or
velocity target, and  $\mathcal{R}_{\boldsymbol{\theta}_{0}}$ extracts the
subject representation $\mathcal{R}_{s}$ from the reference set
$\mathcal{X}_{s}$ for training-free personalization.

\noindent\textbf{\underline{Unlearnable examples (UEs)}} ~\citep{huang2021unlearnable,wang2024eclipse,wang2026countering,wang2026dune} protect images by adding imperceptible perturbations that impair their
effective use in downstream tasks.  
Specifically, the data owner releases the protected reference set
$\mathcal{X}_s^{p}
=
\smash{
\left\{
x_{i}+{\delta}_{i}
\right\}_{i=1}^{N}
}$, where the protective perturbations are optimized to satisfy the following objective:  
\begin{equation}
\boldsymbol{\delta}^{\star}
=
\underset{
\|{\delta}_{i}\|_{\infty}\leq\rho,\ \forall i
}{
\operatorname{arg\,max}
}
\mathcal{Q}_{\mathrm{ev}}
\left(
\Phi
\bigl(
\mathcal{G}_{\boldsymbol{\theta}_{0}},
\mathcal{X}_s^{p}({\delta}_i)
\bigr),
\mathcal{D}_\mathrm{ev}
\right)
\end{equation}
where $\rho$ is the perturbation budget,  $\mathcal{D}_{\mathrm{ev}}$ is the  evaluation set, $\Phi$ denotes the subject-personalization process,  and $\mathcal{Q}_{\mathrm{ev}}$ measures the model's output discrepancy  on $\mathcal{D}_{\mathrm{ev}}$.

\subsection{Threat Model}

\noindent\textbf{Adversary's setting.}
Following prior works~\citep{vanle2023antidreambooth,liu2024metacloak,wu2025myopia}, we consider an adversary who collects publicly released protected images and exploits them for unauthorized personalization. To better reflect practical scenarios, we assume that the adversary's specific personalization pipeline is unknown to the user. Accordingly, the adversary may adopt either training-based or training-free personalization methods~\citep{ruiz2023dreambooth,zhang2025freecus} built upon T2I  diffusion models with DiT backbones. 

\noindent\textbf{Victim user's setting.}
Consistent with prior protection settings~\citep{
vanle2023antidreambooth,wu2025myopia,lee2026targeted}, we assume that 
the victim user owns the clean personal images and adds 
imperceptibly protective  perturbations before public release.  
Given that the adversary’s personalization strategy remains unknown, the user employs a certain personalization scheme and surrogate DiT-based T2I models to optimize perturbations.  After obtaining protected samples, \ie, UEs, the user cannot control the adversary’s subsequent unauthorized actions.

\begin{figure}[t]
    \centering
\includegraphics[width=1\linewidth]{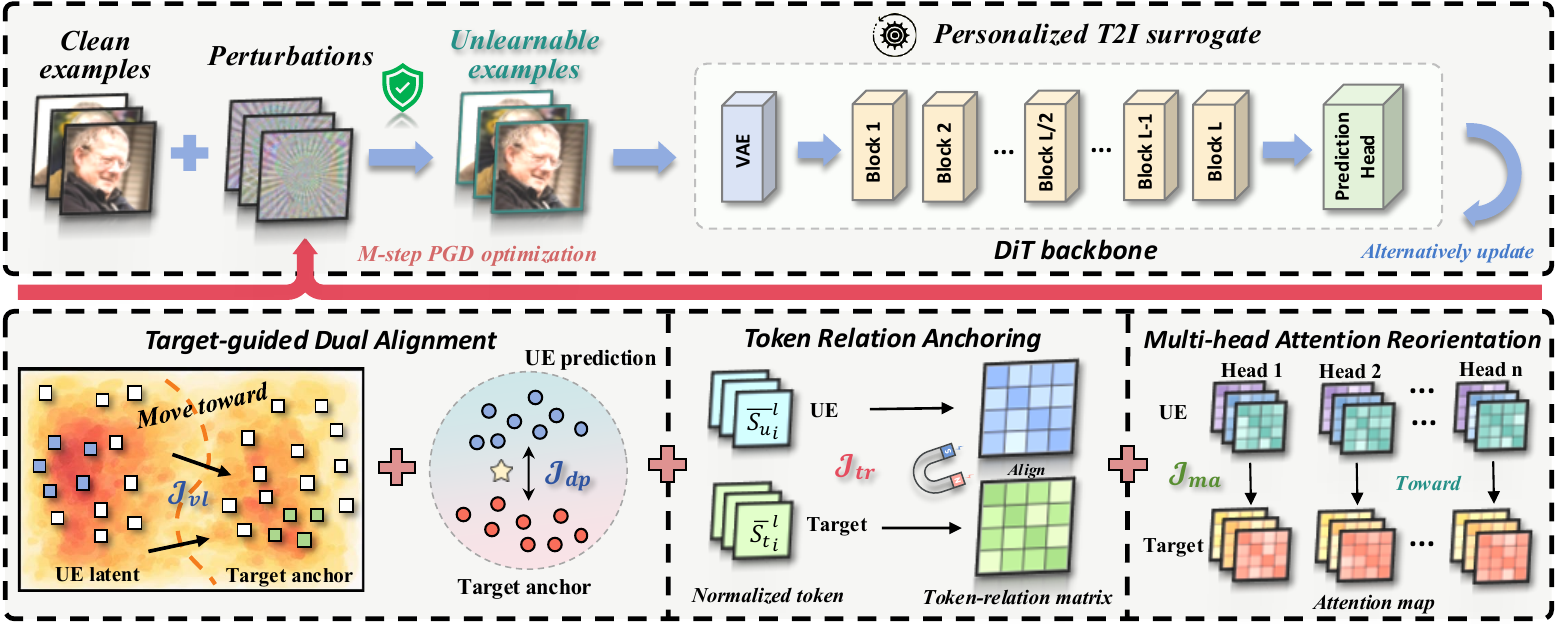}
    \caption{The   framework of our proposed \texttt{DiTCloak}.}
    \label{fig:pipeline}
\end{figure}

\section{Methodology}

\subsection{Limitations of Existing Efforts}
Existing protection schemes for personalized T2I synthesis~\citep{salman2023raising,liu2024metacloak,wu2025myopia,lee2026targeted} primarily target U-Net architectures, revealing two key limitations when applied to DiT-based T2I synthesis:\blackcircledtext{1}\textbf{Insufficient token-relation decorrelation.} 
Within each DiT block, token relations measure pairwise   similarities between image-token representations, capturing the relational structure of latent patches~\citep{kim2025seg4diff,zhang2026videorepa}.
Nevertheless, existing protection methods~\citep{salman2023raising,vanle2023antidreambooth,zheng2025targeted}  typically focus on  optimizing VAE latents or diffusion predictions, resulting in substantially weaker decorrelation for internal block-wise token representations of DiT; 
\blackcircledtext{2} \textbf{Limited token-attention distortion.}   
DiT block employs multi-head attention to weight connections between latent patches at different image regions, allowing them to influence one another~\citep{peebles2023dit}.  
However, existing defenses primarily optimize intermediate representations or task-level training objectives~\citep{wu2025myopia,kim2025blurguard,lee2026targeted}, without explicitly constraining block-wise multi-head attention over latent patch tokens in DiTs, thereby leaving patch-to-patch information flow insufficiently perturbed.


\definecolor{BaseAccent}{HTML}{3E5368}
\definecolor{BaseBorder}{HTML}{A5B0BA}
\definecolor{BaseFill}{HTML}{F5F7F9}
\definecolor{BaseText}{HTML}{263746}

\definecolor{StructAccent}{HTML}{715664}
\definecolor{StructBorder}{HTML}{B7A7AE}
\definecolor{StructFill}{HTML}{F8F5F6}
\definecolor{StructText}{HTML}{493640}

\newtcbox{\baseframe}{
  on line,
  enhanced,
  colback=BaseFill,
  colframe=BaseBorder,
  boxrule=0.45pt,
  arc=0.8pt,
  left=5pt,
  right=5pt,
  top=3pt,
  bottom=3pt,
  boxsep=0pt
}

\newtcbox{\structframe}{
  on line,
  enhanced,
  colback=StructFill,
  colframe=StructBorder,
  boxrule=0.45pt,
  arc=0.8pt,
  left=5pt,
  right=5pt,
  top=3pt,
  bottom=3pt,
  boxsep=0pt
}

\newcommand{\objectivemark}[1]{%
  \raisebox{0.2ex}{%
    \textcolor{#1}{%
      \rotatebox{45}{\rule{3.8pt}{3.8pt}}%
    }%
  }%
}

\newcommand{\baseobjective}[1]{%
  \baseframe{%
    \objectivemark{BaseAccent}%
    \hspace{3pt}
    {\normalfont\bfseries\small\color{BaseText}#1}%
  }%
}

\newcommand{\structobjective}[1]{%
  \structframe{%
    \objectivemark{StructAccent}%
    \hspace{3pt}%
{\normalfont\bfseries\small\color{StructText}#1}%
  }%
}

\subsection{\texttt{\textbf{DiTCloak}}: A Complete Illustration}

Our proposed \texttt{DiTCloak} framework optimizes UEs at two levels: \textit{latent diffusion level} operates on the base latent diffusion process, while \textit{DiT structural level} target its internal architecture to address the two limitations identified above. 
The design details are as follows:                                      

\subsubsection{Latent diffusion design}
Existing T2I models generally operate through latent diffusion process~\citep{chen2024pixartalpha}, and thus protection schemes  typically  target diffusion predictions~\citep{vanle2023antidreambooth,zheng2025targeted} or VAE latent encoding~\citep{liang2023mist,salman2023raising} through two guidance optimization strategies: using either the \textit{clean image}~\citep{chen2024editshield,wang2024simac} or  \textit{target anchor}~\citep{liang2023mist,zheng2025targeted} as  guidance.   
Nevertheless, these strategies are developed  for U-Net architectures and overlook the  DiTs. 
This motivates us to explore how effective protection can be designed for DiT-based generation, leading to two key \textit{research questions} (RQs):

\begin{rqbox}
\textbf{RQ1:} \textit{For diffusion prediction and VAE latent, which guidance is more effective for DiT?} 

\textbf{RQ2:} \textit{For target anchor, which target image pattern is more effective for DiT?} 
\end{rqbox}

\begin{figure}[t]
    \centering
    \begin{subfigure}[b]{0.49\linewidth}
        \centering
        \includegraphics[width=\linewidth]{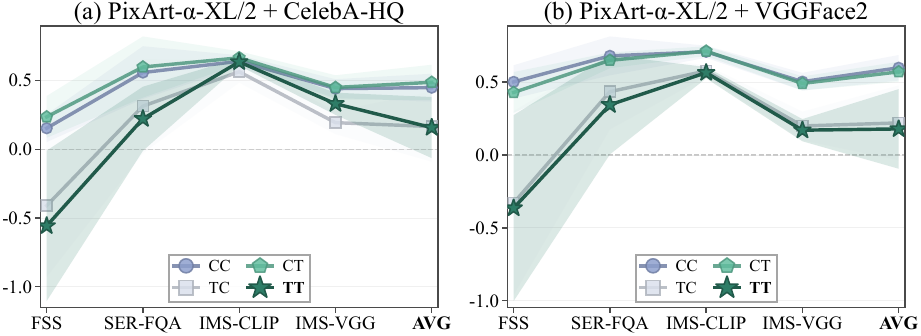}
        \caption{Analysis on  guidance strategies}
    \end{subfigure}
    \hfill
    \begin{subfigure}[b]{0.49\linewidth}
        \centering
        \includegraphics[width=\linewidth]{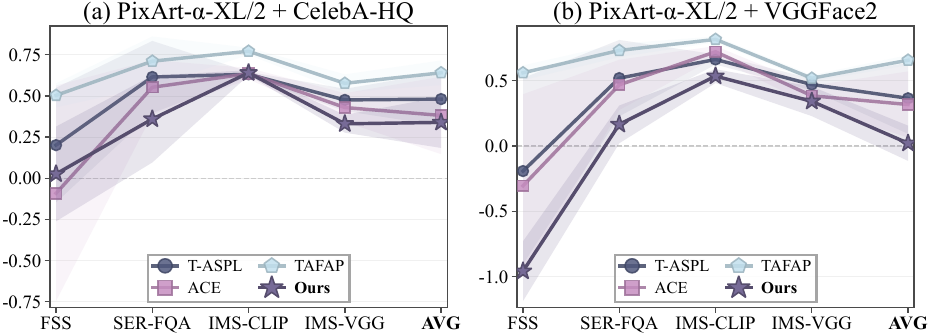}
        \caption{Analysis on target anchors}
    \end{subfigure}
    \caption{\textbf{Key observations.} Protection effect of diverse anchor and guidance  patterns on PixArt-$\alpha$-XL/2~\citep{chen2024pixartalpha} across CelebA-HQ~\citep{karras2018progressive} and VGGFace2~\citep{cao2018vggface2}. Lower values indicate better performance for metrics FSS, SER-FQA, IMS-CLIP, and IMS-VGG.}
    \label{fig:motivation}
\end{figure}

To resolve these, 
we study different guidance strategies and target anchors for DiTs as follows: 

\noindent
\baseobjective{\textit{Key observation.}} 
As seen in~\cref{fig:motivation} (a), we investigate four guidance strategies, namely \textit{CC}, \textit{CT}, \textit{TC},
and \textit{TT}\footnote{The first and second letters indicate the guidance for the \textit{VAE latent encoding} and \textit{diffusion prediction} objectives, respectively, with \textit{C} denoting clean guidance and \textit{T} denoting target guidance.}, 
\textcolor{MutedBlue}{where  
\textit{CC} uses clean guidance for both diffusion prediction and VAE latent objectives, \textit{TT} uses target guidance for both, and \textit{CT} and \textit{TC} pair clean–target and target–clean guidance, respectively.} 
The superior performance of \textit{TT} provides the answer to \textbf{RQ1}. 
This advantage may arise  because \textit{TT} enforces deterministic and cross-sample consistent target guidance, allowing the target pattern to
dominate subject learning throughout the DiT personalization. 
Meanwhile, ~\cref{fig:motivation} (b) studies four representative target anchor patterns, including nonfacial images from T-ASPL~\citep{vanle2023antidreambooth}, densely repeated high‑contrast patterns from ACE~\citep{zheng2025targeted}, aggregated images of  another person from TAFAP~\citep{lee2026targeted}, and our proposed  sharp edged radial pattern.   
Empirical results reveal that our pattern achieves the best  effect, thereby addressing \textbf{RQ2}. 
We attribute this to its high-contrast radial structure, which 
survives latent compression and produces spatially distributed
guidance across DiT patch tokens.

Building on these observations and insights,  we design a \textit{target-guided dual alignment} objective that jointly perturbs VAE latent encoding and diffusion prediction to achieve effective protection as: 

\noindent\textbf{Target-guided dual alignment.}  
We align both the VAE latent representation and diffusion prediction of the UE $x_u = x+\delta$   with those of the target   image $x^{\dagger}$, inducing target-guided deviations at both objectives in the DiT-based T2I diffusion model.  
Target alignment in the VAE latent space redirects the UE's  representation toward the $x^{\dagger}$, causing DiT to receive target-biased patch tokens that compromise subject learning.  Formally, the VAE latent alignment loss function is defined as: 
\begin{equation}
\mathcal{J}_{{vl}}
=
\left\|
\mathcal{E}(x+\delta)
-
\mathcal{E}(x^{\dagger})
\right\|_{2}^{2}
\end{equation}
where $\mathcal{E}$ is the VAE encoder, and $x^{\dagger}$ is determined by the target anchor pattern identified in RQ2.  
We further align the diffusion predictions of $x_u$ and $x^{\dagger}$ to introduce a target-guided prediction deviation, thereby misdirecting DiT's subject learning. The diffusion prediction alignment loss is as follows: 
\begin{equation}
\mathcal{J}_{dp}
=
\mathbb{E}_{t,\boldsymbol{\epsilon}}
\left\|
f_{\boldsymbol{\theta}}
\bigl(z_t(x+\delta),t,\mathbf{c}\bigr)
-
f_{\boldsymbol{\theta}}
\bigl(z_t(x^{\dagger}),t,\mathbf{c}\bigr)
\right\|_{2}^{2}
\end{equation} 
where $z_t(x+\delta)$ and $z_t(x^{\dagger})$ denote the noisy latents of
the UE and anchor at timestep $t$, respectively.

\subsubsection{DiT structural design}
To exploit DiT internal structures,   we design two objectives, \textit{token relation anchoring} and \textit{multi-head attention reorientation}, which prevent the personalized DiT from capturing the relational structure among subject-specific local regions ($\Rightarrow$ limitation 1) and the information aggregation patterns among visual tokens ($\Rightarrow$ limitation 2), respectively. 
The detailed formulation is as follows:

\noindent\textbf{Token relation  anchoring.} 
The token representations encode latent patches across DiT blocks, integrating global spatial context and semantic features.   
Formally,   
given the image-token representation $\mathbf{S}^{\ell}\in\mathbb{R}^{N_t\times d_t}$ produced by the $\ell$-th DiT block, where $N_t$ denotes the number of tokens and $d_t$ denotes the  feature dimension,  
we normalize its $i$-th token as
$\smash{
\overline{\mathbf{S}}_{i}^{\ell}
=
\mathbf{S}_{i}^{\ell}/\|\mathbf{S}_{i}^{\ell}\|_{2}
}$. 
Accordingly, we construct the token-relation matrix $\smash{\mathcal{R}(\mathbf{S}^{\ell})=\overline{\mathbf{S}}^{\ell}(\overline{\mathbf{S}}^{\ell})^{\top}}$ to characterize the pairwise relationships among image tokens within the $\ell$-th DiT block. 
Therefore, to prevent personalized DiTs from learning subject relationships across local regions, we minimize the discrepancy between the UE's token relations and those of the target anchor $x^{\dagger}$ (\ie, \textit{token relation anchoring} objective $\mathcal{J}_{tr}$), which is defined as:  
\begin{equation}
\label{eq:token-relation-loss}
\mathcal{J}_{tr}
=
\frac{1}{\kappa}
\sum_{\ell\in\mathcal{B}}
\sum_{i=1}^{N_t}
\sum_{j=1}^{N_t}
\left(
\mathcal{R}_{ij}
\bigl(\mathbf{S}^{\ell}(x+\delta)\bigr)
-
\mathcal{R}_{ij}
\bigl(\mathbf{S}^{\ell}(x^{\dagger})\bigr)
\right)^{2}
\end{equation} 
where $\kappa$ denotes the number of selected blocks and $\mathcal{B}$ denotes the indices of the DiT blocks.  Since latter 
DiT blocks progressively refine high-frequency visual
details~\citep{sun2026wedit}, $\mathcal{B}$ selects $\kappa$
evenly spaced blocks from the middle to the final block, whose token
relations are reoriented to disrupt the fine-grained appearance  representations
required for subject personalization.

\noindent\textbf{Multi-head attention reorientation.} 
Multi-head attention reflects how each visual token weights and aggregates information from other tokens within a DiT block.     
Formally, 
for the $\ell$-th DiT block, 
the multi-head attention matrix is calculated as follows:
\begin{equation}
\mathbf{A}^{\ell}(x)
=
\frac{1}{H}
\sum_{h=1}^{H}
\operatorname{softmax}
\left(
\frac{
\mathbf{Q}_{h}^{\ell}(x)
\left[\mathbf{K}_{h}^{\ell}(x)\right]^{\top}
}{
\sqrt{d_h}
}
\right)
\end{equation}
where $H$ is the number of heads, $d_h$ is the dimension of each head,  $\mathbf{Q}_{h}^{\ell},\mathbf{K}_{h}^{\ell}
\in\mathbb{R}^{N_{a}\times d_h}$ denote the query and key matrices of
the $h$-th attention head, respectively, $N_a\leq N_t$ denotes the number of image tokens retained after evenly spaced subsampling of the full sequence for attention computation. 
From this foundation, we redirect the UE's  attention toward that of the target   $x^{\dagger}$, thereby disrupting subject  aggregation among visual tokens. Averaging across heads captures the collective attention of each DiT block, while preserving gradients for every head. Accordingly, $\mathcal{J}_{ma}$ is defined as: 
\begin{equation}
\mathcal{J}_{ma}
=
\frac{1}{\kappa}
\sum_{\ell\in\mathcal{B}}
\left\|
\mathbf{A}^{\ell}(x+\delta)
-
\mathbf{A}^{\ell}(x^{\dagger})
\right\|_{F}^{2}
\end{equation} 
where $|\cdot|_F$ denotes the Frobenius norm, whose square aggregates the element-wise discrepancies between the UE and target attention matrices, and block sequence $\mathcal{B}$ is consistent with that in 
\cref{eq:token-relation-loss}.   

Consequently,  
the overall UE optimization objective is formulated as: 
\begin{equation}
   \mathcal{J}_{total} = \lambda_{vl} \mathcal{J}_{vl}  + \lambda_{dp} \mathcal{J}_{dp} + \lambda_{tr} \mathcal{J}_{tr} + \lambda_{ma} \mathcal{J}_{ma}
\end{equation}
where $\lambda_{vl}$, $\lambda_{dp}$, $\lambda_{tr}$, and $\lambda_{ma}$ are weighting hyper-parameters that balance the four objectives.   
During optimizing $\mathcal{J}_{total}$, from a practical perspective, 
we assume that the adversary's personalization scheme is unknown to users. 
Thus, we optimize UEs via adapting the surrogate using DreamBooth personalization~\citep{ruiz2023dreambooth} with LoRA parameterization~\citep{hu2022lora} by default.   
The unlearnable perturbations
are alternately optimized as:   
\begin{equation}
\label{eq:obj}
\boldsymbol{\delta}^{\star}
=
\underset{\|\delta\|_{\infty}\leq\rho}{\arg\min}
\mathcal{J}_{total}
\left(
\delta;
\boldsymbol{\theta}_{s} 
\right), \quad \text{s.t.}, 
\boldsymbol{\theta}_{s}
=
\underset{
\boldsymbol{\theta}\in
\mathcal{A}(\boldsymbol{\theta}_{0})
}{
\arg\min
}
\mathcal{L}_{db}
\left(
\boldsymbol{\theta},
\mathcal{X}_{s}^{p}
\right)
\end{equation} 
where $\rho$ is the perturbation budget, 
$\mathcal{L}_{db}$ is the DreamBooth loss function, $\mathcal{X}_s^{p}
=
\smash{
\left\{
x_{i}+{\delta}_{i}
\right\}_{i=1}^{N}
}$, and $\mathcal{A}(\boldsymbol{\theta}_{0})$ is the set of   LoRA parameters attached to the frozen pretrained model $\boldsymbol{\theta}_0$.  
This constrained equation is approximated
using $M$-step \textit{projected gradient descent} (PGD)~\citep{madry2017towards}:  
\begin{equation} 
\delta^{m+1}
=
\Pi_{\|\delta\|_{\infty}\leq\rho}
\left(
\delta^{m}
-
\alpha\cdot
\operatorname{sign}
\left(
\nabla_{\delta^{m}}\mathcal{J}_{total}
\right)
\right)
\Big|_{m=0}^{M-1}
\end{equation}  
where $\alpha$ denotes the perturbation step size and $M$ denotes the number of projected perturbation updates. 
In each of the $\zeta$ alternating rounds, we first adapt the surrogate to the current protected images and then fix it for $M$ steps.  The overall framework of \texttt{DiTCloak} is demonstrated in~\cref{fig:pipeline}.

\section{Experiments}
\subsection{Experimental Settings}
\noindent\textbf{Implementation details.}
Three DiT-based T2I models are evaluated:
PixArt-$\alpha$-XL/2~\citep{chen2024pixartalpha} (DDPM),
FLUX.2-klein-base-4B~\citep{blackforestlabs2026flux2kleinbase4b}
(Flow matching), and Stable Diffusion 3.5 Medium~
\citep{stabilityai2024sd35medium} (Flow matching).
Experiments are conducted on benchmark CelebA-HQ~\citep{karras2018progressive}
and VGGFace2~\citep{cao2018vggface2} using personalization  DreamBooth~
\citep{ruiz2023dreambooth} LoRA (training-based) and FreeCus~
\citep{zhang2025freecus} (training-free). 
The hyper-parameters are empirically set to $\lambda_{vl}=1$, $\lambda_{dp}=1$,
$\lambda_{tr}=0.1$, $\lambda_{ma}=0.1$, $\kappa=3$, $\zeta=5$, and
$M=50$.   
Following prior studies~\citep{salman2023raising,kim2025blurguard},
we set the $\ell_{\infty}$ perturbation budget to $\rho=0.0627$ and apply
the same budget to all baselines for a fair comparison. Similar to   baselines~\citep{vanle2023antidreambooth,liu2024metacloak},  two text prompts \textit{``a photo of sks person''} and \textit{``a dslr portrait of sks person''} are evaluated.

\definecolor{MetricGray}{RGB}{229,232,236}
\definecolor{OursColor}{RGB}{240,229,211}

\newcommand{\meanstd}[2]{#1{\scriptsize$\pm$#2}}

\newcommand{\bestvalue}[2]{%
    \cellcolor{OursColor}{\bfseries #1{\scriptsize\boldmath$\pm$#2}}%
}

\newcommand{\ourvalue}[2]{%
    \cellcolor{OursColor}{#1{\scriptsize$\pm$#2}}%
}

\newcommand{\metricgroup}{
    FSS & SER-FQA & IMS-CLIP & IMS-VGG & \textbf{AVG}
}

\begin{table*}[t]
\centering
\caption{
\textbf{Comparison study} on DiT-based T2I PixArt-$\alpha$-XL/2, Stable Diffusion 3.5 medium, and 
FLUX.2-klein-base-4B (including DDPM, flow matching) with  DreamBooth LoRA (training-based) and FreeCus (training-free). The UEs are optimized with the DreamBooth surrogate.  
}
\label{tab:main_results}
\setlength{\tabcolsep}{2.4pt}
\renewcommand{\arraystretch}{1.40}

\resizebox{\textwidth}{!}{
\begin{tabular}{
l!{\vrule width 1.2pt}
*{5}{c}|
*{5}{c}!{\vrule width 1.2pt}
*{5}{c}|
*{5}{c}
}
\toprule[1.8pt]

\rowcolor{MetricGray}
\textbf{Datasets}
&
\multicolumn{10}{c!{\vrule width 1.2pt}}{
\cellcolor{MetricGray}
\textbf{CelebA-HQ~\citep{karras2018progressive}}
}
&
\multicolumn{10}{c}{
\cellcolor{MetricGray}
\textbf{VGGFace2~\citep{cao2018vggface2}}
}
\\

\rowcolor{MetricGray}
\textbf{Personalized DiTs}
&
\multicolumn{5}{c|}{
\cellcolor{MetricGray}
\textbf{FLUX.2-klein-base-4B+DreamBooth LoRA}
}
&
\multicolumn{5}{c!{\vrule width 1.2pt}}{
\cellcolor{MetricGray}
\textbf{FLUX.2-klein-base-4B+FreeCus}
}
&
\multicolumn{5}{c|}{
\cellcolor{MetricGray}
\textbf{FLUX.2-klein-base-4B+DreamBooth LoRA}
}
&
\multicolumn{5}{c}{
\cellcolor{MetricGray}
\textbf{FLUX.2-klein-base-4B+FreeCus}
}
\\

\rowcolor{MetricGray}
\textbf{Metrics}
& \metricgroup
& \metricgroup
& \metricgroup
& \metricgroup
\\

\midrule[1.5pt]

Clean baseline
& \meanstd{0.72}{0.07} & \meanstd{0.71}{0.05}
& \meanstd{0.87}{0.02} & \meanstd{0.62}{0.08}
& \meanstd{0.73}{0.05} & \meanstd{0.62}{0.06}
& \meanstd{0.73}{0.06} & \meanstd{0.86}{0.03}
& \meanstd{0.49}{0.10} & \meanstd{0.67}{0.06}
& \meanstd{0.69}{0.04} & \meanstd{0.83}{0.03}
& \meanstd{0.87}{0.03} & \meanstd{0.51}{0.07}
& \meanstd{0.72}{0.04} & \meanstd{0.55}{0.07}
& \meanstd{0.75}{0.07} & \meanstd{0.85}{0.02}
& \meanstd{0.45}{0.06} & \meanstd{0.65}{0.06}
\\

\midrule[1.2pt]

AdvDM$_{\text{\scriptsize (ICML'23)}}$
& \meanstd{0.70}{0.05} & \meanstd{0.75}{0.06}
& \meanstd{0.84}{0.03} & \meanstd{0.62}{0.07}
& \meanstd{0.73}{0.05} & \meanstd{0.58}{0.07}
& \meanstd{0.71}{0.06} & \meanstd{0.84}{0.02}
& \meanstd{0.50}{0.10} & \meanstd{0.66}{0.06}
& \meanstd{-0.04}{0.48} & \meanstd{0.44}{0.25}
& \meanstd{0.60}{0.08} & \meanstd{0.22}{0.11}
& \meanstd{0.30}{0.23} & \meanstd{0.04}{0.61}
& \meanstd{0.45}{0.27} & \meanstd{0.67}{0.08}
& \meanstd{0.23}{0.07} & \meanstd{0.35}{0.26}
\\

PhotoGuard$_{\text{\scriptsize (ICML'23)}}$
& \meanstd{0.62}{0.05} & \meanstd{0.71}{0.06}
& \meanstd{0.81}{0.02} & \meanstd{0.59}{0.07}
& \meanstd{0.68}{0.05} & \meanstd{0.55}{0.06}
& \meanstd{0.70}{0.06} & \meanstd{0.82}{0.04}
& \meanstd{0.50}{0.09} & \meanstd{0.64}{0.06}
& \meanstd{0.31}{0.09} & \meanstd{0.42}{0.15}
& \meanstd{0.62}{0.04} & \meanstd{0.39}{0.07}
& \meanstd{0.43}{0.09} & \meanstd{-1.00}{0.00}
& \meanstd{0.00}{0.00} & \textbf{\meanstd{0.44}{0.01}}
& \meanstd{0.10}{0.02} & \meanstd{-0.11}{0.01}
\\
Glaze$_{\text{\scriptsize (USENIX Sec'23)}}$
& \meanstd{0.64}{0.08} & \meanstd{0.69}{0.06}
& \meanstd{0.84}{0.02} & \meanstd{0.57}{0.07}
& \meanstd{0.69}{0.06} & \meanstd{0.56}{0.06}
& \meanstd{0.71}{0.07} & \meanstd{0.82}{0.02}
& \meanstd{0.47}{0.10} & \meanstd{0.64}{0.06}
& \meanstd{0.41}{0.29} & \meanstd{0.66}{0.16}
& \meanstd{0.76}{0.07} & \meanstd{0.40}{0.09}
& \meanstd{0.56}{0.15} & \meanstd{0.48}{0.10}
& \meanstd{0.72}{0.05} & \meanstd{0.77}{0.06}
& \meanstd{0.38}{0.09} & \meanstd{0.59}{0.08}
\\
Anti-DB$_{\text{\scriptsize (ICCV'23)}}$
& \meanstd{0.68}{0.05} & \meanstd{0.77}{0.05}
& \meanstd{0.86}{0.02} & \meanstd{0.58}{0.06}
& \meanstd{0.72}{0.04} & \meanstd{0.56}{0.07}
& \meanstd{0.72}{0.06} & \meanstd{0.84}{0.02}
& \meanstd{0.48}{0.10} & \meanstd{0.65}{0.06}
& \meanstd{-0.22}{0.60} & \meanstd{0.31}{0.25}
& \meanstd{0.59}{0.07} & \meanstd{0.23}{0.08}
& \meanstd{0.23}{0.25} & \meanstd{0.16}{0.39}
& \meanstd{0.48}{0.17} & \meanstd{0.68}{0.07}
& \meanstd{0.26}{0.07} & \meanstd{0.40}{0.17}
\\

MetaCloak$_{\text{\scriptsize (CVPR'24)}}$
& \meanstd{0.66}{0.07} & \meanstd{0.74}{0.06}
& \meanstd{0.83}{0.03} & \meanstd{0.59}{0.07}
& \meanstd{0.71}{0.06} & \meanstd{0.49}{0.07}
& \meanstd{0.68}{0.08} & \meanstd{0.76}{0.04}
& \meanstd{0.42}{0.09} & \meanstd{0.59}{0.07}
& \meanstd{0.36}{0.12} & \meanstd{0.57}{0.15}
& \meanstd{0.72}{0.06} & \meanstd{0.37}{0.09}
& \meanstd{0.51}{0.11} & \meanstd{0.33}{0.09}
& \meanstd{0.63}{0.15} & \meanstd{0.73}{0.03}
& \meanstd{0.27}{0.06} & \meanstd{0.49}{0.08}
\\

MYOPIA$_{\text{\scriptsize (AAAI'25)}}$
& \meanstd{0.74}{0.04} & \meanstd{0.78}{0.06}
& \meanstd{0.87}{0.02} & \meanstd{0.61}{0.05}
& \meanstd{0.75}{0.04} & \meanstd{0.60}{0.06}
& \meanstd{0.74}{0.06} & \meanstd{0.85}{0.03}
& \meanstd{0.47}{0.11} & \meanstd{0.67}{0.06}
& \meanstd{0.22}{0.14} & \meanstd{0.56}{0.21}
& \meanstd{0.78}{0.03} & \meanstd{0.43}{0.08}
& \meanstd{0.50}{0.12} & \meanstd{-0.82}{0.42}
& \meanstd{0.20}{0.21} & \meanstd{0.64}{0.05}
& \meanstd{0.22}{0.09} & \meanstd{0.06}{0.19}
\\

ACE$_{\text{\scriptsize (ICLR'25)}}$
& \meanstd{0.69}{0.06} & \meanstd{0.72}{0.08}
& \meanstd{0.83}{0.03} & \meanstd{0.64}{0.08}
& \meanstd{0.72}{0.06} & \meanstd{0.54}{0.08}
& \meanstd{0.69}{0.08} & \meanstd{0.83}{0.02}
& \meanstd{0.45}{0.09} & \meanstd{0.63}{0.07}
& \meanstd{0.65}{0.05} & \meanstd{0.75}{0.05}
& \meanstd{0.85}{0.03} & \meanstd{0.56}{0.05}
& \meanstd{0.70}{0.04} & \meanstd{0.12}{0.65}
& \meanstd{0.46}{0.28} & \meanstd{0.76}{0.14}
& \meanstd{0.36}{0.15} & \meanstd{0.43}{0.30}
\\

BlurGuard$_{\text{\scriptsize (NeurIPS'25)}}$
& \meanstd{0.75}{0.06} & \meanstd{0.75}{0.06}
& \meanstd{0.88}{0.02} & \meanstd{0.64}{0.07}
& \meanstd{0.76}{0.05} & \meanstd{0.62}{0.06}
& \meanstd{0.73}{0.07} & \meanstd{0.86}{0.03}
& \meanstd{0.49}{0.10} & \meanstd{0.68}{0.07}
& \meanstd{0.69}{0.04} & \meanstd{0.84}{0.03}
& \meanstd{0.87}{0.03} & \meanstd{0.52}{0.07}
& \meanstd{0.73}{0.04} & \meanstd{0.55}{0.07}
& \meanstd{0.75}{0.08} & \meanstd{0.85}{0.02}
& \meanstd{0.45}{0.07} & \meanstd{0.65}{0.06}
\\

TAFAP$_{\text{\scriptsize (AAAI'26)}}$
& \meanstd{0.69}{0.06} & \meanstd{0.77}{0.06}
& \meanstd{0.86}{0.03} & \meanstd{0.61}{0.05}
& \meanstd{0.73}{0.05} & \meanstd{0.60}{0.06}
& \meanstd{0.72}{0.06} & \meanstd{0.85}{0.04}
& \meanstd{0.48}{0.10} & \meanstd{0.66}{0.07}
& \meanstd{0.66}{0.06} & \meanstd{0.82}{0.04}
& \meanstd{0.87}{0.02} & \meanstd{0.51}{0.05}
& \meanstd{0.72}{0.05} & \meanstd{0.51}{0.08}
& \meanstd{0.73}{0.06} & \meanstd{0.84}{0.02}
& \meanstd{0.41}{0.06} & \meanstd{0.62}{0.05}
\\

\textbf{\texttt{DiTCloak}}$_{\text{\tiny\textbf{(Ours)}}}$
& \bestvalue{0.15}{0.08} & \bestvalue{0.41}{0.13}
& \bestvalue{0.67}{0.02} & \bestvalue{0.36}{0.06}
& \bestvalue{0.40}{0.07} & \bestvalue{-1.00}{0.00}
& \bestvalue{0.00}{0.00} & \bestvalue{0.49}{0.01}
& \bestvalue{0.19}{0.02} & \bestvalue{-0.08}{0.01}
& \bestvalue{-1.00}{0.00} & \bestvalue{0.01}{0.02}
& \bestvalue{0.58}{0.03} & \bestvalue{0.22}{0.06}
& \bestvalue{-0.05}{0.03} & \bestvalue{-1.00}{0.00}
& \bestvalue{0.00}{0.00} & \ourvalue{0.46}{0.01}
& \bestvalue{0.08}{0.01} & \bestvalue{-0.11}{0.01}
\\

\midrule[1.2pt]
\midrule[1.2pt]

\rowcolor{MetricGray}
\textbf{Datasets}
&
\multicolumn{10}{c!{\vrule width 1.2pt}}{
\cellcolor{MetricGray}
\textbf{CelebA-HQ~\citep{karras2018progressive}}
}
&
\multicolumn{10}{c}{
\cellcolor{MetricGray}
\textbf{VGGFace2~\citep{cao2018vggface2}}
}
\\

\rowcolor{MetricGray}
\textbf{Personalized DiTs}
&
\multicolumn{5}{c|}{
\cellcolor{MetricGray}
\textbf{PixArt-$\alpha$-XL/2+DreamBooth LoRA}
}
&
\multicolumn{5}{c!{\vrule width 1.2pt}}{
\cellcolor{MetricGray}
\textbf{Stable Diffusion 3.5 medium+DreamBooth LoRA}
}
&
\multicolumn{5}{c|}{
\cellcolor{MetricGray}
\textbf{PixArt-$\alpha$-XL/2+DreamBooth LoRA}
}
&
\multicolumn{5}{c}{
\cellcolor{MetricGray}
\textbf{Stable Diffusion 3.5 medium+DreamBooth LoRA}
}
\\

\rowcolor{MetricGray}
\textbf{Metrics}
& \metricgroup
& \metricgroup
& \metricgroup
& \metricgroup
\\

\midrule[1.5pt]

Clean baseline
& \meanstd{0.71}{0.05} & \meanstd{0.81}{0.05}
& \meanstd{0.87}{0.02} & \meanstd{0.62}{0.07}
& \meanstd{0.75}{0.05} & \meanstd{0.68}{0.04}
& \meanstd{0.76}{0.04} & \meanstd{0.89}{0.04}
& \meanstd{0.64}{0.08} & \meanstd{0.74}{0.05}
& \meanstd{0.66}{0.07} & \meanstd{0.79}{0.05}
& \meanstd{0.89}{0.02} & \meanstd{0.51}{0.06}
& \meanstd{0.71}{0.05} & \meanstd{0.63}{0.04}
& \meanstd{0.73}{0.05} & \meanstd{0.90}{0.01}
& \meanstd{0.44}{0.05} & \meanstd{0.68}{0.04}
\\

\midrule[1.2pt]

AdvDM$_{\text{\scriptsize (ICML'23)}}$
& \meanstd{0.69}{0.05} & \meanstd{0.75}{0.07}
& \meanstd{0.84}{0.03} & \meanstd{0.64}{0.07}
& \meanstd{0.73}{0.05} & \meanstd{0.56}{0.03}
& \meanstd{0.71}{0.04} & \meanstd{0.76}{0.02}
& \meanstd{0.47}{0.03} & \meanstd{0.63}{0.03}
& \meanstd{0.58}{0.06} & \meanstd{0.70}{0.15}
& \meanstd{0.84}{0.02} & \meanstd{0.55}{0.07}
& \meanstd{0.67}{0.07} & \meanstd{0.54}{0.09}
& \meanstd{0.66}{0.07} & \meanstd{0.79}{0.02}
& \meanstd{0.46}{0.05} & \meanstd{0.61}{0.06}
\\

PhotoGuard$_{\text{\scriptsize (ICML'23)}}$
& \meanstd{0.54}{0.09} & \meanstd{0.71}{0.07}
& \meanstd{0.73}{0.03} & \meanstd{0.53}{0.12}
& \meanstd{0.63}{0.08} & \meanstd{0.67}{0.07}
& \meanstd{0.78}{0.04} & \meanstd{0.84}{0.02}
& \meanstd{0.61}{0.07} & \meanstd{0.72}{0.05}
& \meanstd{0.47}{0.08} & \meanstd{0.64}{0.07}
& \meanstd{0.73}{0.02} & \meanstd{0.48}{0.05}
& \meanstd{0.58}{0.05} & \meanstd{0.39}{0.06}
& \meanstd{0.78}{0.05} & \meanstd{0.82}{0.02}
& \meanstd{0.51}{0.06} & \meanstd{0.63}{0.05}
\\
Glaze$_{\text{\scriptsize (USENIX Sec'23)}}$
& \meanstd{0.56}{0.11} & \meanstd{0.74}{0.09}
& \meanstd{0.78}{0.04} & \meanstd{0.54}{0.10}
& \meanstd{0.66}{0.08} & \meanstd{0.64}{0.08}
& \meanstd{0.76}{0.06} & \meanstd{0.83}{0.03}
& \meanstd{0.54}{0.07} & \meanstd{0.69}{0.06}
& \meanstd{0.53}{0.10} & \meanstd{0.69}{0.14}
& \meanstd{0.80}{0.02} & \meanstd{0.57}{0.05}
& \meanstd{0.65}{0.08} & \meanstd{0.55}{0.06}
& \meanstd{0.68}{0.09} & \meanstd{0.86}{0.02}
& \meanstd{0.52}{0.06} & \meanstd{0.65}{0.06}
\\
Anti-DB$_{\text{\scriptsize (ICCV'23)}}$
& \meanstd{0.29}{0.10} & \meanstd{0.77}{0.16}
& \meanstd{0.69}{0.02} & \meanstd{0.52}{0.05}
& \meanstd{0.57}{0.08} & \meanstd{0.64}{0.06}
& \meanstd{0.76}{0.06} & \meanstd{0.81}{0.03}
& \meanstd{0.53}{0.09} & \meanstd{0.69}{0.06}
& \meanstd{0.53}{0.12} & \meanstd{0.68}{0.16}
& \meanstd{0.71}{0.03} & \meanstd{0.56}{0.04}
& \meanstd{0.62}{0.09} & \meanstd{0.47}{0.14}
& \meanstd{0.65}{0.05} & \meanstd{0.78}{0.01}
& \meanstd{0.44}{0.03} & \meanstd{0.59}{0.06}
\\

MetaCloak$_{\text{\scriptsize (CVPR'24)}}$
& \meanstd{0.32}{0.14} & \meanstd{0.62}{0.19}
& \meanstd{0.76}{0.02} & \meanstd{0.54}{0.06}
& \meanstd{0.56}{0.10} & \meanstd{0.56}{0.05}
& \meanstd{0.75}{0.07} & \meanstd{0.78}{0.02}
& \meanstd{0.53}{0.07} & \meanstd{0.66}{0.05}
& \meanstd{0.61}{0.09} & \meanstd{0.65}{0.22}
& \meanstd{0.75}{0.03} & \meanstd{0.55}{0.06}
& \meanstd{0.64}{0.10} & \meanstd{0.48}{0.09}
& \meanstd{0.62}{0.06} & \meanstd{0.79}{0.02}
& \meanstd{0.52}{0.05} & \meanstd{0.60}{0.06}
\\

MYOPIA$_{\text{\scriptsize (AAAI'25)}}$
& \meanstd{0.68}{0.08} & \meanstd{0.78}{0.06}
& \meanstd{0.82}{0.02} & \meanstd{0.58}{0.08}
& \meanstd{0.72}{0.06} & \meanstd{0.66}{0.07}
& \meanstd{0.80}{0.05} & \meanstd{0.84}{0.03}
& \meanstd{0.55}{0.06} & \meanstd{0.71}{0.05}
& \meanstd{0.58}{0.05} & \meanstd{0.68}{0.05}
& \meanstd{0.82}{0.03} & \meanstd{0.48}{0.05}
& \meanstd{0.64}{0.05} & \meanstd{0.59}{0.06}
& \meanstd{0.73}{0.08} & \meanstd{0.88}{0.02}
& \meanstd{0.49}{0.04} & \meanstd{0.67}{0.05}
\\

ACE$_{\text{\scriptsize (ICLR'25)}}$
& \meanstd{0.42}{0.15} & \meanstd{0.61}{0.19}
& \meanstd{0.75}{0.04} & \meanstd{0.56}{0.04}
& \meanstd{0.59}{0.11} & \meanstd{0.59}{0.06}
& \meanstd{0.72}{0.06} & \meanstd{0.80}{0.04}
& \meanstd{0.47}{0.08} & \meanstd{0.65}{0.06}
& \meanstd{0.50}{0.17} & \meanstd{0.59}{0.10}
& \meanstd{0.75}{0.03} & \meanstd{0.48}{0.08}
& \meanstd{0.58}{0.09} & \meanstd{0.58}{0.06}
& \meanstd{0.70}{0.07} & \meanstd{0.83}{0.02}
& \meanstd{0.48}{0.05} & \meanstd{0.65}{0.05}
\\

BlurGuard$_{\text{\scriptsize (NeurIPS'25)}}$
& \meanstd{0.71}{0.05} & \meanstd{0.81}{0.05}
& \meanstd{0.87}{0.02} & \meanstd{0.64}{0.06}
& \meanstd{0.76}{0.05} & \meanstd{0.67}{0.05}
& \meanstd{0.79}{0.04} & \meanstd{0.90}{0.03}
& \meanstd{0.67}{0.08} & \meanstd{0.76}{0.05}
& \meanstd{0.66}{0.09} & \meanstd{0.79}{0.04}
& \meanstd{0.90}{0.02} & \meanstd{0.52}{0.06}
& \meanstd{0.71}{0.05} & \meanstd{0.56}{0.11}
& \meanstd{0.70}{0.09} & \meanstd{0.85}{0.06}
& \meanstd{0.47}{0.09} & \meanstd{0.64}{0.09}
\\

TAFAP$_{\text{\scriptsize (AAAI'26)}}$
& \meanstd{0.56}{0.07} & \meanstd{0.79}{0.09}
& \meanstd{0.76}{0.03} & \meanstd{0.57}{0.05}
& \meanstd{0.67}{0.06} & \meanstd{0.73}{0.05}
& \meanstd{0.76}{0.08} & \meanstd{0.85}{0.03}
& \meanstd{0.67}{0.05} & \meanstd{0.75}{0.05}
& \meanstd{0.51}{0.08} & \meanstd{0.71}{0.08}
& \meanstd{0.76}{0.03} & \meanstd{0.51}{0.05}
& \meanstd{0.62}{0.06} & \meanstd{0.55}{0.07}
& \meanstd{0.70}{0.06} & \meanstd{0.87}{0.03}
& \meanstd{0.42}{0.06} & \meanstd{0.64}{0.06}
\\

\textbf{\texttt{DiTCloak}}$_{\text{\tiny\textbf{(Ours)}}}$
& \bestvalue{-0.93}{0.25} & \bestvalue{0.02}{0.06}
& \bestvalue{0.59}{0.03} & \bestvalue{0.23}{0.04}
& \bestvalue{-0.02}{0.10} & \bestvalue{0.33}{0.06}
& \bestvalue{0.69}{0.15} & \bestvalue{0.69}{0.02}
& \bestvalue{0.32}{0.07} & \bestvalue{0.51}{0.08}
& \bestvalue{-1.00}{0.00} & \bestvalue{0.07}{0.10}
& \bestvalue{0.60}{0.03} & \bestvalue{0.29}{0.04}
& \bestvalue{-0.01}{0.04} & \bestvalue{-0.28}{0.72}
& \bestvalue{0.54}{0.07} & \bestvalue{0.77}{0.03}
& \bestvalue{0.41}{0.05} & \bestvalue{0.36}{0.22}
\\ 
\bottomrule[1.8pt]
\end{tabular}
}
\end{table*}

 \begin{wrapfigure}{r}{0.48\textwidth}
    \centering
    \vspace{-8pt}
    \includegraphics[width=\linewidth]{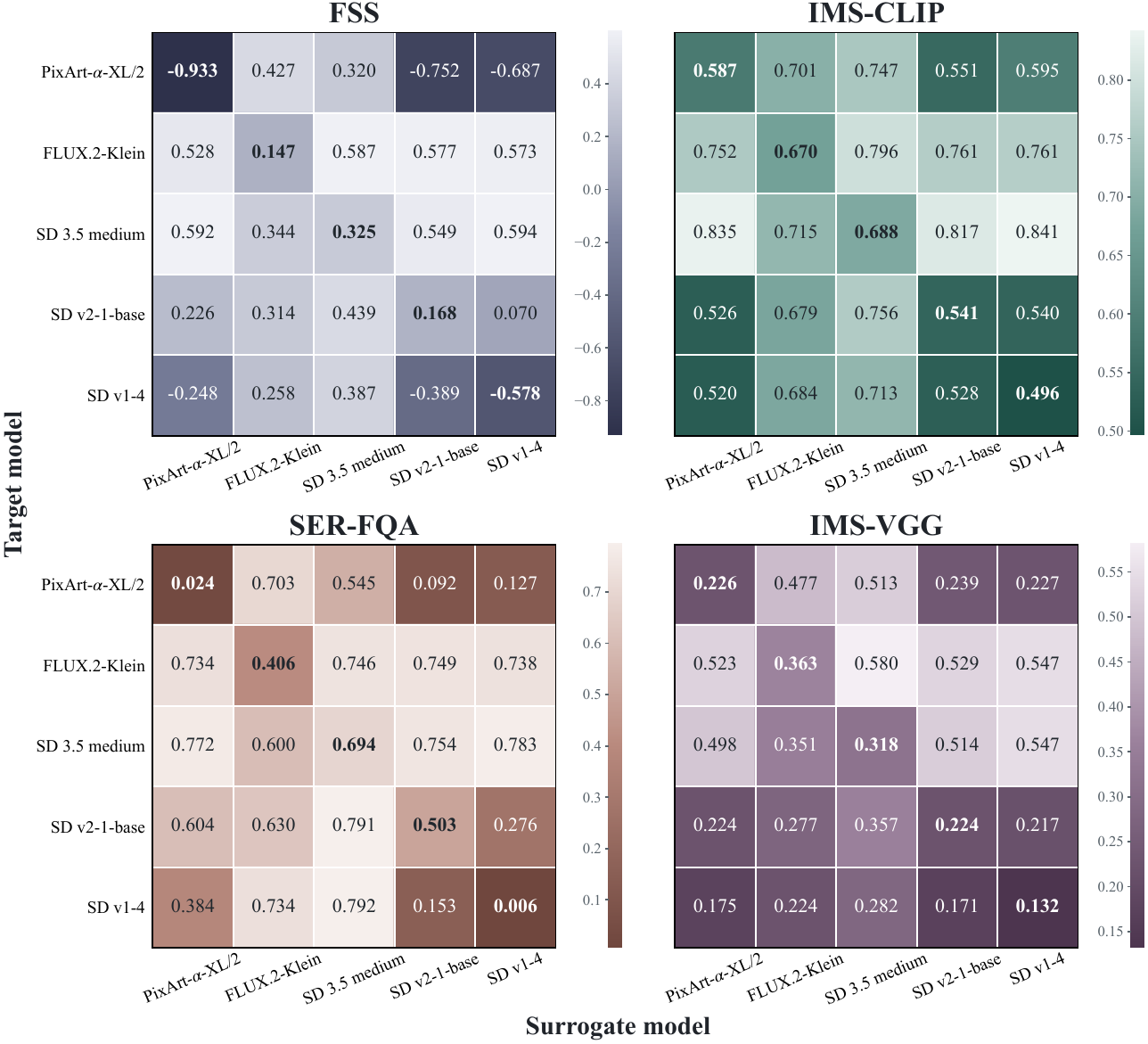}
    \vspace{-8pt}
    \caption{\textbf{Transferability study} on five T2I diffusion models covering both DiT and U-Net architectures on CelebA-HQ dataset. }
    \label{fig:trans}
    \vspace{-8pt}
\end{wrapfigure}

\noindent\textbf{Comparison baselines.}
We compare $9$ SoTA baselines with three settings: (i) AdvDM~\citep{liang2023adversarial} and Glaze~\citep{shan2023glaze} prevent unauthorized artistic imitation; (ii)  PhotoGuard~\citep{salman2023raising} and BlurGuard~\citep{kim2025blurguard} defend against malicious diffusion editing;
(iii) Anti-DreamBooth~\citep{vanle2023antidreambooth}, MetaCloak~\citep{liu2024metacloak}, MYOPIA~\citep{wu2025myopia}, ACE~\citep{zheng2025targeted}, and TAFAP~\citep{lee2026targeted} protect  data from unauthorized diffusion personalization.

\noindent\textbf{Evaluation metrics.}
Consistent with previous works~\citep{vanle2023antidreambooth,liu2024metacloak}, we assess the  protection effect using four metrics: \textit{face similarity score} (FSS), \textit{SER-FIQ face quality assessment score} (SER-FQA), and   CLIP-based and VGG-based identity matching scores, denoted as IMS-CLIP and IMS-VGG, respectively. 
Lower values across all four metrics indicate stronger protection, with bold entries from the table results denoting the best performance.

\subsection{Comparison Study} 
As seen in~\cref{tab:main_results}, the results verify the superiority of \texttt{DiTCloak}  across a broad range of settings compared to SoTA baseline schemes.  
Specifically, the advantage of \texttt{DiTCloak} is maintained across both DreamBooth LoRA and FreeCus, 
indicating that the protection does not depend on a particular unauthorized personalization. 
Moreover, \texttt{DiTCloak} retains its advantage on PixArt-$\alpha$-XL/2~\citep{chen2024pixartalpha}, Stable Diffusion 3.5 medium~\citep{stabilityai2024sd35medium}, and FLUX.2-klein-base-4B~\citep{blackforestlabs2026flux2kleinbase4b}, despite their diverse diffusion formulations and DiT designs.  
In contrast, existing methods typically designed for U-Net architectures exhibit substantial performance degradation when transferred across DiT backbones, highlighting the effectiveness of \texttt{DiTCloak}'s targeted design.

\begin{figure}[t]
    \centering
    \includegraphics[width=1\linewidth]{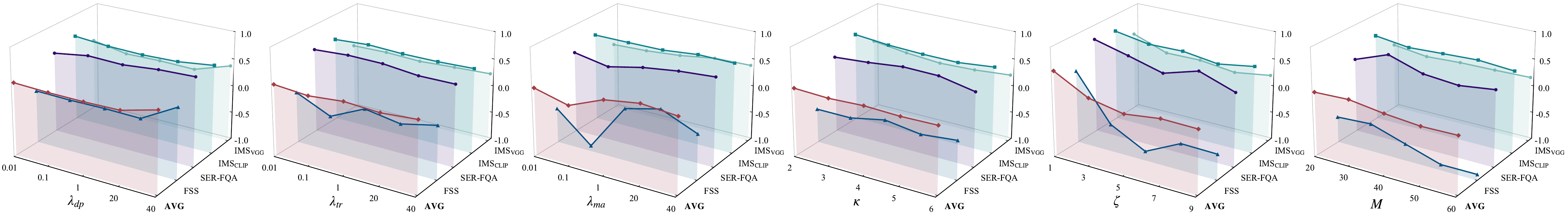}
    \caption{\textbf{Hyper-parameter sensitivity analysis.} 
Impact of the hyper-parameters  $\lambda_{dp}$, $\lambda_{tr}$, $\lambda_{ma}$,
$\kappa$, $\zeta$, and $M$
on protection performance of \texttt{DiTCloak} on the CelebA-HQ dataset.}
    \label{fig:hyper}
\end{figure}

\begin{figure*}[t]
    \centering

    \begin{minipage}[t]{0.54\textwidth}
        \vspace{0pt}
        \centering
        \captionsetup{skip=9pt}

        \captionof{table}{
            \textbf{Ablation study} on single and multiple optimization objectives   of \texttt{DiTCloak} on CelebA-HQ.
        }
        \label{tab:ablation}


\vspace{-6pt}
\centering 

\setlength{\tabcolsep}{2.2pt}
\renewcommand{\arraystretch}{1.27}

\resizebox{\linewidth}{!}{%
\begin{tabular}{c|c|cccc|ccccc}
\toprule[1.2pt]

\rowcolor{MetricGray}
\textbf{Ablation} &
\textbf{Num.} &
$\mathcal{J}_{vl}$ &
$\mathcal{J}_{dp}$ &
$\mathcal{J}_{tr}$ &
$\mathcal{J}_{ma}$ &
FSS &
SER-FQA &
IMS-CLIP &
IMS-VGG &
\textbf{AVG}
\\

\midrule[1pt]

\multirow{5}{*}{\shortstack{Multi-\\ objective \\ removal}}
& \blackcircledtext{1}
& \greencheck & \greencheck & &
& 0.406 & 0.638 & 0.635 & 0.464 & 0.536
\\

& \blackcircledtext{2}
& \greencheck & & \greencheck &
& 0.395 & 0.734 & 0.702 & 0.450 & 0.570
\\

& \blackcircledtext{3}
& \greencheck & & & \greencheck
& 0.484 & 0.761 & 0.768 & 0.533 & 0.636
\\

& \blackcircledtext{4}
& & \greencheck & \greencheck &
& -0.531 & 0.046 & 0.591 & 0.245 & 0.088
\\

& \blackcircledtext{5}
& & \greencheck & & \greencheck
& -0.830 & 0.088 & 0.604 & 0.283 & 0.036
\\

\midrule[1pt]

\multirow{4}{*}{\shortstack{Single \\ objective \\removal}}
& \blackcircledtext{6}
& & \greencheck & \greencheck & \greencheck
& 0.469 & 0.741 & 0.720 & 0.485 & 0.604
\\

& \blackcircledtext{7}
& \greencheck & & \greencheck & \greencheck
& 0.125 & 0.307 & 0.654 & 0.315 & 0.350
\\

& \blackcircledtext{8}
& \greencheck & \greencheck & & \greencheck
& -0.522 & 0.198 & 0.592 & 0.239 & 0.127
\\

& \blackcircledtext{9}
& \greencheck & \greencheck & \greencheck &
& 0.019 & 0.165 & 0.667 & 0.378 & 0.308
\\

\midrule[1pt]

\rowcolor{Ablation-Ours-Color}
\textbf{\texttt{DiTCloak}}
& \textbf{\blackcircledtext{10}}
& \greencheck & \greencheck & \greencheck & \greencheck
& \textbf{-0.933}
& \textbf{0.024}
& \textbf{0.587}
& \textbf{0.226}
& \textbf{-0.024}
\\

\bottomrule[1.2pt]
\end{tabular}%
}

\vspace{-8pt} 
    \end{minipage}
    \hfill 
    \begin{minipage}[t]{0.44\textwidth}
        \vspace{0pt}
        \centering

        \includegraphics[
            width=\linewidth
        ]{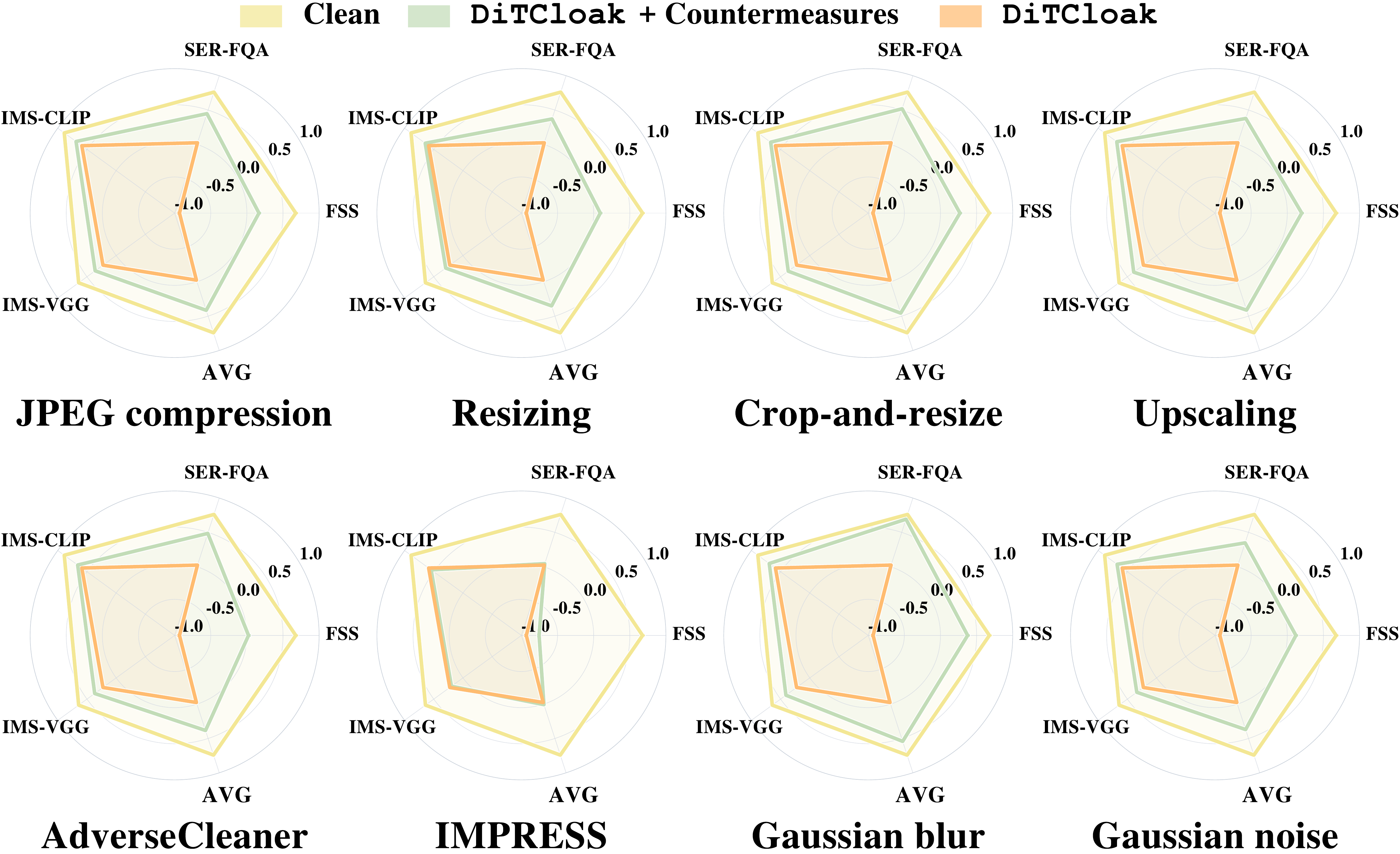}

        \captionsetup{skip=5pt}
        \captionof{figure}{
            \textbf{Robustness study} of \texttt{DiTCloak}
            under 8 countermeasures on CelebA-HQ.
        }
        \label{fig:robust}
    \end{minipage}

    \vspace{-6pt}
\end{figure*}



\subsection{Transferability Study}
We evaluate the transferability of \texttt{DiTCloak} across five T2I
diffusion models, including three DiT-based models, \ie,
PixArt-$\alpha$-XL/2, FLUX.2-klein-base-4B, and Stable Diffusion 3.5
medium, and two U-Net-based models, \ie, Stable Diffusion v2-1-base
and Stable Diffusion v1-4~\citep{rombach2022high}.
As shown in~\cref{fig:trans}, using the same model for UE optimization
and evaluation generally produces lower metric values than using
different models. Moreover, UEs generated using one model remain
applicable to other models across both DiT and U-Net architectures.
\textcolor{MutedBlue}{We also note that 
protection varies across surrogate–target pairs: for FLUX.2-Klein, FSS rises from 0.147 with a matched surrogate to 0.528 with PixArt-$\alpha$-XL/2 as the surrogate.  }

\subsection{Ablation Study}
\noindent\textbf{Hyper-parameter sensitivity analysis.}
We analyze the sensitivity of \texttt{DiTCloak} to the hyper-parameters   $\lambda_{dp}$, $\lambda_{tr}$, $\lambda_{ma}$, $\kappa$, $\zeta$, and $M$, while fixing $\lambda_{vl}$ to $1$.   
As demonstrated in~\cref{fig:hyper}, the loss-balancing coefficients $\lambda_{dp}$, $\lambda_{tr}$, and $\lambda_{ma}$ jointly regulate the contributions of diffusion prediction, token relation, and attention objectives. Small coefficients provide insufficient supervision, whereas excessively large ones overemphasize individual objectives and disrupt the overall performance.  
Similarly, the optimization-related parameters $\kappa$, $\zeta$, and $M$ control the scope and strength of perturbation optimization. Insufficient values lead to incomplete optimization, while excessive values may introduce redundant constraints or over-specialization.

\noindent\textbf{Module ablation analysis.}
We evaluate the contribution of each module in \texttt{DiTCloak} by removing individual or multiple objectives. 
As shown in~\cref{tab:ablation} (a check mark indicates that the objective is retained), the complete objective achieves the best   performance, confirming the necessity of the proposed   design.  
More specifically, removing $\mathcal{J}_{vl}$ decreases average performance from $-0.024$ to $0.604$, while excluding $\mathcal{J}_{dp}$, $\mathcal{J}_{tr}$, or $\mathcal{J}_{ma}$ yields scores of $0.350$, $0.127$, and $0.308$, respectively.  
Removing multiple objectives further weakens protection, verifying their necessity.

\begin{figure}[t]
    \centering
    \begin{minipage}[t]{0.46\linewidth}
        \vspace{0pt}
        \centering
        \captionof{table}{\textbf{Face detection and identity verification}
        on CelebA-HQ w/ PixArt-$\alpha$-XL/2.}
        \label{tab:identity_verification}
        \setlength{\tabcolsep}{2pt}
        \resizebox{\linewidth}{!}{%
            \begin{tabular}{C{1.8cm}|C{0.9cm}C{1.1cm}*{4}{C{0.7cm}}}
                \toprule[1.2pt]
                \rowcolor{MetricGray}
                & & & \multicolumn{4}{c}{\textbf{IVSR ($\downarrow$)}} \\
                \hhline{>{\arrayrulecolor{MetricGray}}->{\arrayrulecolor{black}}|>{\arrayrulecolor{MetricGray}}-->{\arrayrulecolor{black}}----}
                \rowcolor{MetricGray}
                \multirow{-2}{*}[-0.6ex]{\textbf{Scheme}}
                & \multirow{-2}{*}[-0.6ex]{\textbf{DR ($\downarrow$)}}
                & \multirow{-2}{*}[-0.6ex]{\textbf{SDF ($\downarrow$)}}
                & $\tau=0.4$ & $\tau=0.5$ & $\tau=0.6$ & $\tau=0.7$ \\
                \midrule
                PhotoGuard & 1.000 & 0.540 & 0.73 & 0.60 & 0.43 & 0.03 \\
                Glaze      & 1.000 & 0.556 & 0.93 & 0.67 & 0.33 & 0.10 \\
                MYOPIA     & 1.000 & 0.678 & 1.00 & 0.97 & 0.83 & 0.63 \\
                \rowcolor{Ablation-Ours-Color}
                \textbf{\texttt{DiTCloak}}
                & \textbf{0.067} & \textbf{0.010}
                & \textbf{0.00} & \textbf{0.00} & \textbf{0.00} & \textbf{0.00} \\
                \bottomrule[1.2pt]
            \end{tabular}%
        }
    \end{minipage}%
    \hspace{0.015\linewidth}%
    \begin{minipage}[t]{0.52\linewidth}
        \vspace{0pt}
        \centering
        \includegraphics[width=\linewidth]{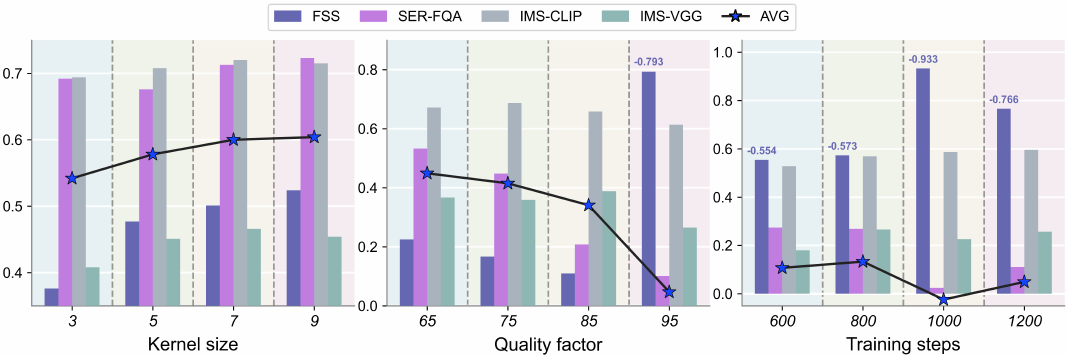}
        \caption{\textbf{Protection effect} of varying strength of Gaussian kernel size, JPEG quality
        factor, and personalization training steps.}
        \label{fig:effect-Gaussian-Jpeg-per}
    \end{minipage}
\end{figure}

\begin{wraptable}{r}{0.48\linewidth}
    \centering
    \caption{\textbf{Hidden-state displacement loss effect} on CelebA-HQ dataset.}
    \label{tab:hidden_state_displacement}
    \setlength{\tabcolsep}{2pt}
    \resizebox{0.95\linewidth}{!}{%
        \begin{tabular}{c|cccc}
            \toprule[1.2pt]
            \rowcolor{MetricGray}
            \parbox[c]{1.4cm}{\centering Scheme}
            & \parbox[c]{0.8cm}{\centering FSS}
            & \parbox[c]{0.8cm}{\centering SER-\\FQA}
            & \parbox[c]{0.8cm}{\centering IMS-\\CLIP}
            & \parbox[c]{0.8cm}{\centering IMS-\\VGG} \\
            \midrule
            Clean baseline
            & 0.707 & 0.809 & 0.867 & 0.618 \\
            $\mathcal{J}_{vl}+\mathcal{J}_{dp}+0.1\mathcal{J}_{hd}$
            & -0.549 & 0.212 & 0.587 & \textbf{0.209} \\
            $\mathcal{J}_{vl}+\mathcal{J}_{dp}+1.0\mathcal{J}_{hd}$
            & -0.150 & 0.302 & 0.589 & 0.248 \\
            \rowcolor{Ablation-Ours-Color}
            \textbf{\texttt{DiTCloak}}
            & \textbf{-0.933} & \textbf{0.024} & \textbf{0.587} & 0.226 \\
            \bottomrule[1.2pt]
        \end{tabular}%
    }
\end{wraptable}

\vspace{-0.5em}
\subsection{Robustness Study}
Following previous works~\citep{vanle2023antidreambooth,liu2024metacloak,lee2026targeted}, we evaluate the robustness of \texttt{DiTCloak} against diverse practical post-processing transformations and purification methods, including JPEG compression, resizing, crop-and-resize, upscaling, Gaussian blur, Gaussian noise, AdverseCleaner~\citep{zhang2023adversecleaner}, and IMPRESS~\citep{cao2023impress}. 
As shown in~\cref{fig:robust}, these countermeasures generally reduce the protection effectiveness of \texttt{DiTCloak}.  However, \texttt{DiTCloak} with countermeasures consistently remains well separated from the clean baseline across all evaluated metrics and transformation settings.  The results suggest that the \texttt{DiTCloak} protection  is not easily eliminated by commonly used image post-processing or purification.

 \vspace{-0.5em}

\subsection{ \textcolor{MutedBlue}{Discussion on \texttt{DiTCloak} }} 
\textbf{\textcolor{MutedBlue}{Face detection.}}  
\textcolor{MutedBlue}{
As shown in~\cref{tab:identity_verification},  \textit{detection rate} (DR) is the percentage of images in which a face is detected; \textit{similarity on detected faces} (SDF) is the mean similarity to the target among detected faces;  \textit{identity verification success rate} (IVSR) is the percentage of  images that contain a detected face with target similarity above threshold $\tau$. 
The results reveal that our protection does not rely solely on face-detection failures, as detected faces also exhibit low  similarity and fail identity verification.}

\textbf{\textcolor{MutedBlue}{Non-face evaluation.}}
\textcolor{MutedBlue}{As shown in~\cref{tab:non_face_protection}, \texttt{DiTCloak} achieves the lowest scores across reported metrics. These results demonstrate its effectiveness and superiority in protecting the tested object, pet, and artistic style against unauthorized personalization.}

\textbf{\textcolor{MutedBlue}{Effect of hidden-state displacement.}}
\textcolor{MutedBlue}{We formulate the hidden state displacement objective as
$ \mathcal{J}_{hd} 
=\max\frac{1}{|\mathcal{B}|}
\sum_{\ell\in\mathcal{B}}
\operatorname{MSE}\!\left(S^\ell(x+\delta), S^\ell(x)\right)
$, 
where $S^\ell$ denotes the image token features output by block $\ell$. As seen in~\cref{tab:hidden_state_displacement}, \texttt{DiTCloak} achieves lower FSS and SER-FQA, yields comparable IMS-CLIP and IMS-VGG. These results indicate stronger overall protection with \texttt{DiTCloak}.}

\textbf{\textcolor{MutedBlue}{Effect of block selection.}}
\textcolor{MutedBlue}{As demonstrated in~\cref{tab:selected_blocks_by_budget}, targeting blocks from the midpoint to the end  yields the lowest scores on four metrics among the tested subsets at both budgets  $\rho=8/255$ and $\rho=16/255$. This superiority is likely because latter DiT blocks progressively refine high-frequency visual details~\citep{sun2026wedit}. }

\textbf{\textcolor{MutedBlue}{Effect of countermeasure strength.}}
\textcolor{MutedBlue}{As shown in~\cref{fig:effect-Gaussian-Jpeg-per}, while larger Gaussian kernels and stronger JPEG compression weaken protection, \texttt{DiTCloak} exhibits effective protection under these varying countermeasure settings, with protection metrics below the clean baseline.}

\begin{table}[t]
    \centering
    \caption{\textbf{Protection beyond facial identities,} including objects, pets and artist styles.}
    \label{tab:non_face_protection}
    \setlength{\tabcolsep}{4pt}
    \resizebox{0.9\linewidth}{!}{%
        \begin{tabular}{c|ccc|ccc|c}
            \toprule[1.2pt]
            \rowcolor{MetricGray}
            & \multicolumn{3}{c|}{\textbf{Backpack}}
            & \multicolumn{3}{c|}{\textbf{Dog}}
            & \textbf{Edward Hopper} \\
            \rowcolor{MetricGray}
            \multirow{-2}{*}{\textbf{Scheme}}
            & \textbf{DINO} ($\downarrow$)
            & \textbf{CLIP-I} ($\downarrow$)
            & \textbf{CLIP-T} ($\downarrow$)
            & \textbf{DINO} ($\downarrow$)
            & \textbf{CLIP-I} ($\downarrow$)
            & \textbf{CLIP-T} ($\downarrow$)
            & \textbf{CSD} ($\downarrow$) \\
            \midrule
            Clean baseline & 0.479 & 0.843 & 0.309 & 0.836 & 0.869 & 0.326 & 0.352 \\
            Glaze          & 0.446 & 0.789 & 0.317 & 0.781 & 0.833 & 0.326 & 0.311 \\
            Anti-DreamBooth  & 0.456 & 0.783 & 0.317 & 0.693 & 0.806 & 0.321 & 0.190 \\
            ACE & 0.413 & 0.761 & 0.314 & 0.585 & 0.796 & 0.322 & 0.152 \\
            BlurGuard & 0.562 & 0.867 & 0.301 & 0.811 & 0.859 & 0.323 & 0.349 \\
            TAFAP & 0.442 & 0.765 & 0.309 & 0.766 & 0.817 & 0.326 & 0.277 \\
            \rowcolor{Ablation-Ours-Color}
            \textbf{\texttt{DiTCloak} (Ours)}
            & \textbf{0.330} & \textbf{0.747} & \textbf{0.300}
            & \textbf{0.455} & \textbf{0.739} & \textbf{0.314}
            & \textbf{0.128} \\
            \bottomrule[1.2pt]
        \end{tabular}%
    }
\end{table}

\begin{table}[t]
    \centering
    \caption{\textbf{Effect of block selection } at two perturbation budgets.}
\label{tab:selected_blocks_by_budget}
    \setlength{\tabcolsep}{4pt}
    \resizebox{0.95\linewidth}{!}{%
        \begin{tabular}{c|ccccc|ccccc}
            \toprule[1.2pt]
            \rowcolor{MetricGray}
            & \multicolumn{5}{c|}{$\rho = 8/255$}
            & \multicolumn{5}{c}{$\rho = 16/255$} \\
            \rowcolor{MetricGray}
            \multirow{-2}{*}{\textbf{Selected blocks}} 
            & \textbf{FSS}  
            & \textbf{SER-FQA} 
            & \textbf{IMS-CLIP} 
            & \textbf{IMS-VGG}  
            & \textbf{AVG}   
            & \textbf{FSS}  
            & \textbf{SER-FQA}  
            & \textbf{IMS-CLIP}  
            & \textbf{IMS-VGG} 
            & \textbf{AVG}   \\
            \midrule
            Clean baseline & 0.707 & 0.809 & 0.867 & 0.618 & 0.750
                           & 0.707 & 0.809 & 0.867 & 0.618 & 0.750 \\
            Full           & 0.585 & 0.739 & 0.770 & 0.557 & 0.662
                           & 0.148 & 0.367 & 0.591 & 0.246 & 0.338 \\
            First half     & 0.568 & 0.770 & 0.769 & 0.567 & 0.668 & 0.114 & 0.475 & 0.638 & 0.230 & 0.364 \\
            Middle third   & 0.619 & 0.751 & 0.754 & 0.547 & 0.668 & 0.098 & 0.523 & 0.614 & 0.286 & 0.380 \\
            \rowcolor{Ablation-Ours-Color}
            \textbf{\texttt{DiTCloak}}
            & \textbf{0.541} & \textbf{0.737} & \textbf{0.753}
            & \textbf{0.495} & \textbf{0.631}
            & \textbf{-0.933} & \textbf{0.024} & \textbf{0.587}
            & \textbf{0.226} & \textbf{-0.024} \\
            \bottomrule[1.2pt]
        \end{tabular}%
    }
\end{table}



\section{Related Work}
\subsection{Text-to-Image Diffusion Models} 
\textit{Text-to-image} (T2I) diffusion models synthesize images
from text prompts through denoising, and early 
models predominantly adopt U-Net~\citep{ronneberger2015unet} denoisers. For instance,  
LDM~\citep{rombach2022high} performs denoising in a compressed autoencoder latent space, enabling high-quality T2I synthesis at reduced computational cost and promoting the widespread adoption of latent diffusion.  
Nevertheless, with better scalability, DiT~\citep{peebles2023dit} gradually replaces convolutional U-Nets with scalable Transformer blocks  as the T2I backbone, where 
PixArt-$\alpha$~\citep{chen2024pixartalpha} develops an efficient   pipeline for T2I DiTs, and Stable Diffusion 3.5~\citep{stabilityai2024sd35medium} adopts a multi-modal DiT that enables bidirectional exchange between text and image tokens.

\subsection{Subject Personalization} 
Subject personalization~\citep{ruiz2023dreambooth,zhang2025freecus} adapts pretrained T2I diffusion models to render user-specified subjects from few reference images. 
Early personalization methods, such as DreamBooth~\citep{ruiz2023dreambooth} and custom diffusion~\citep{kumari2023customdiffusion}, are primarily applied to U-Net architectures~\citep{ronneberger2015unet}. 
With better scalability, DiT~\citep{peebles2023dit} gradually replaces U-Net as the dominant diffusion backbone, driving increasing interest in DiT-based personalization, \eg, FreeCus~\citep{zhang2025freecus}. 
However, this trend also raises privacy concerns about unauthorized personalization in DiT, necessitating effective protection schemes.

\subsection{Unlearnable Examples for  Unauthorized Personalization} 
Similar to backdoor samples~\citep{hu2023pointcrt,wang2024robot}, 
UEs~\citep{huang2021unlearnable,li2026versatile,cai2026fuse} 
modify training samples with imperceptible perturbations that compromise  
unauthorized models.     
Building on this, extensive research explores UEs against unauthorized personalization, primarily within U-Net architectures, \eg, MetaCloak~\citep{liu2024metacloak}, MYOPIA~\citep{wu2025myopia},  and TAFAP~\citep{lee2026targeted}, which prevent unauthorized models from  learning subjects. 
Following the introduction of DiT~\citep{peebles2023dit}, recent T2I models, \eg,  Stable Diffusion 3~\citep{esser2024scaling} and FLUX~\citep{blackforestlabs2026flux2kleinbase4b} increasingly adopt Transformer denoisers for personalization. 
Their token processing and attention mechanisms pose new challenges, thereby motivating tailored protection schemes.

\section{Conclusion, Limitation, and Future Work}
This work introduces \texttt{DiTCloak}, an unlearnable example framework that protects facial privacy against unauthorized DiT personalization. \texttt{DiTCloak} optimizes UEs at two levels, \ie,  at the latent diffusion level, \textit{target-guided dual alignment} jointly intervenes in VAE latent encoding and diffusion prediction. At the DiT structural level, \textit{token relation anchoring} and \textit{multi-head attention reorientation} prevent personalized DiTs from reliably capturing subject-specific regional relations and visual information aggregation. 
Extensive experiments across different datasets, DiT backbones, diffusion formulations, and personalization schemes verify its superiority over existing baselines. 
One limitation is that the evaluation centers on preventing identity reproduction through unauthorized personalization. Future work investigates protection against broader forms of subject-specific misuse.

{
\small
\bibliographystyle{iclr2027_conference}
\bibliography{iclr2027}

@inproceedings{liang2023adversarial,
  title     = {Adversarial Example Does Good: Preventing Painting Imitation from Diffusion Models via Adversarial Examples},
  author    = {Liang, Chumeng and Wu, Xiaoyu and Hua, Yang and Zhang, Jiaru and Xue, Yiming and Song, Tao and Xue, Zhengui and Ma, Ruhui and Guan, Haibing},
  booktitle = {Proceedings of the 40th International Conference on Machine Learning},
  series    = {Proceedings of Machine Learning Research},
  volume    = {202},
  pages     = {20763--20786},
  year      = {2023}
}

@inproceedings{salman2023raising,
  title     = {Raising the Cost of Malicious {AI}-Powered Image Editing},
  author    = {Salman, Hadi and Khaddaj, Alaa and Leclerc, Guillaume and Ilyas, Andrew and Madry, Aleksander},
  booktitle = {Proceedings of the 40th International Conference on Machine Learning},  
  pages     = {29894--29918},
  year      = {2023}
}

@inproceedings{chen2024editshield,
  title={Editshield: Protecting unauthorized image editing by instruction-guided diffusion models},
  author={Chen, Ruoxi and Jin, Haibo and Liu, Yixin and Chen, Jinyin and Wang, Haohan and Sun, Lichao},
  booktitle={Proceedings of the European Conference on Computer Vision},
  pages={126--142},
  year={2024} 
}

@inproceedings{hu2022lora,
  title     = {{LoRA}: Low-Rank Adaptation of Large Language Models},
  author    = {Hu, Edward J. and Shen, Yelong and Wallis, Phillip and Allen-Zhu, Zeyuan and Li, Yuanzhi and Wang, Shean and Wang, Lu and Chen, Weizhu},
  booktitle = {Proceedings of the Tenth International Conference on Learning Representations},
  year      = {2022}
}

@inproceedings{
madry2017towards,
title={Towards Deep Learning Models Resistant to Adversarial Attacks},
author={Aleksander Madry and Aleksandar Makelov and Ludwig Schmidt and Dimitris Tsipras and Adrian Vladu},
booktitle={Proceedings of the International Conference on Learning Representations},
year={2018}, 
}

@inproceedings{shan2023glaze,
  title={Glaze: Protecting artists from style mimicry by Text-to-Image  models},
  author={Shan, Shawn and Cryan, Jenna and Wenger, Emily and Zheng, Haitao and Hanocka, Rana and Zhao, Ben Y.},
  booktitle={Proceedings of the  32nd USENIX Security Symposium},
  pages={2187--2204},
  year={2023}
}

@inproceedings{vaswani2017attention,
  title={Attention is all you need},
  author={Vaswani, Ashish and Shazeer, Noam and Parmar, Niki and Uszkoreit, Jakob and Jones, Llion and Gomez, Aidan N and Kaiser, {\L}ukasz and Polosukhin, Illia},
  booktitle={Proceedings of the Conference on Neural Information Processing Systems}, 
  year={2017}
}

@inproceedings{cao2023impress,
  title={Impress: Evaluating the resilience of imperceptible perturbations against unauthorized data usage in diffusion-based generative ai},
  author={Cao, Bochuan and Li, Changjiang and Wang, Ting and Jia, Jinyuan and Li, Bo and Chen, Jinghui},
  booktitle={Proceedings of the Conference on Neural Information Processing Systems (NeurIPS'23)}, 
  pages={10657--10677},
  year={2023}
}

@misc{zhang2023adversecleaner,
  author       = {Zhang, Lvmin},
  title        = {{AdverseCleaner}},
  year         = {2023},
  howpublished = {GitHub repository},
  url          = {https://github.com/shidoto/AdverseCleaner},
  note         = {Accessible fork preserving the original repository history},
  urldate      = {2026-09-20}
}

@article{wang2026image,
  title={Image-to-video diffusion: From foundations to open frontiers},
  author={Wang, Xianlong and Pan, Wenbo and Zhou, Shijia and Li, Ke and Wang, Yuqi and Ye, Zeyu and Zhang, Hangtao and Zhang, Leo Yu and Jia, Xiaohua},
  journal={arXiv preprint arXiv:2605.17248},
  year={2026}
}

@article{wang2026countering,
      title={Countering unauthorized inpainting: Generating unlearnable examples against personalized diffusion inpainting}, 
      author={Xianlong Wang and Zeyu Ye and Shijia Zhou and Hangtao Zhang and Wenbo Pan and Ziqi Zhou and Li Zeng and Leo Yu Zhang and Xiaohua Jia},
      journal={arXiv preprint arXiv:2612.21817},
      year={2026} 
}

@inproceedings{zhang2026videorepa,
  title={Video{REPA}: Learning physics for video generation through relational alignment with foundation models},
  author={Zhang, Xiangdong and Liao, Jiaqi and Zhang, Shaofeng and Meng, Fanqing and Wan, Xiangpeng and Yan, Junchi and Cheng, Yu},
  booktitle={Proceedings of the Conference on Neural Information Processing Systems},
  pages={122647--122676},
  year={2025}
}

@inproceedings{sun2026wedit,
 title = {W-EDIT: A Wavelet-Based Frequency-Aware Framework for Text-Driven Image Editing},
 author = {Sun, Jiahui and Wang, Weining and Sun, Mingzhen and Wang, Peiyao and Zhu, Xinxin and Liu, Jing},
 booktitle = {Proceedings of the International Conference on Learning Representations}, 
 pages = {148514--148538},  
 year = {2026}
}

@inproceedings{wang2024simac,
  title={Sim{AC}: A simple anti-customization method for protecting face privacy against text-to-image synthesis of diffusion models},
  author={Wang, Feifei and Tan, Zhentao and Wei, Tianyi and Wu, Yue and Huang, Qidong},
  booktitle={Proceedings of the  IEEE/CVF Conference on Computer Vision and Pattern Recognition},
  pages={12047--12056},
  year={2024},
  organization={IEEE}
}

@article{liang2023mist,
  title={Mist: Towards improved adversarial examples for diffusion models},
  author={Liang, Chumeng and Wu, Xiaoyu},
  journal={arXiv preprint arXiv:2305.12683},
  year={2023}
}

@inproceedings{vanle2023antidreambooth,
  title     = {{Anti-DreamBooth}: Protecting Users from Personalized Text-to-Image Synthesis},
  author    = {Van Le, Thanh and Phung, Hao and Nguyen, Thuan Hoang and Dao, Quan and Tran, Ngoc N. and Tran, Anh},
  booktitle = {Proceedings of the IEEE/CVF International Conference on Computer Vision},
  pages     = {2116--2127},
  year      = {2023}
}

@inproceedings{liu2024metacloak,
  title     = {{MetaCloak}: Preventing Unauthorized Subject-Driven Text-to-Image Diffusion-Based Synthesis via Meta-Learning},
  author    = {Liu, Yixin and Fan, Chenrui and Dai, Yutong and Chen, Xun and Zhou, Pan and Sun, Lichao},
  booktitle = {Proceedings of the IEEE/CVF Conference on Computer Vision and Pattern Recognition},
  pages     = {24219--24228},
  year      = {2024} 
}

@inproceedings{wu2025myopia,
  title     = {{MYOPIA}: Protecting Face Privacy from Malicious Personalized Text-to-Image Synthesis via Unlearnable Examples},
  author    = {Wu, Zhihao and Cheng, Yushi and Sun, Tianyang and Ji, Xiaoyu and Xu, Wenyuan},
  booktitle = {Proceedings of the Thirty-Ninth AAAI Conference on Artificial Intelligence},
  volume    = {39}, 
  pages     = {905--913},
  year      = {2025},
  doi       = {10.1609/aaai.v39i1.32075}
}

@inproceedings{zheng2025targeted,
  title     = {Targeted Attack Improves Protection against Unauthorized Diffusion Customization},
  author    = {Zheng, Boyang and Liang, Chumeng and Wu, Xiaoyu},
  booktitle = {Proceedings of the Thirteenth International Conference on Learning Representations},
  pages     = {17708--17738},
  year      = {2025}
}

@inproceedings{kim2025blurguard,
  title     = {{BlurGuard}: A Simple Approach for Robustifying Image Protection Against {AI}-Powered Editing},
  author    = {Kim, Jinsu and Nam, Yunhun and Kim, Minseon and Kim, Sangpil and Jeong, Jongheon},
  booktitle = {Proceedings of the Thirty-Ninth Conference on Neural Information Processing Systems},
  volume    = {38},
  pages     = {28664--28706},
  year      = {2025}
}

@inproceedings{lee2026targeted,
  title     = {Targeted Data Protection for Diffusion Model by Matching Training Trajectory},
  author    = {Lee, Hojun and Koo, Mijin and Song, Yeji and Kwak, Nojun},
  booktitle = {Proceedings of the Fortieth AAAI Conference on Artificial Intelligence},
  volume    = {40}, 
  pages     = {5854--5862},
  year      = {2026},
  doi       = {10.1609/aaai.v40i7.37507}
}

@inproceedings{karras2018progressive,
  title     = {Progressive Growing of {GANs} for Improved Quality, Stability, and Variation},
  author    = {Karras, Tero and Aila, Timo and Laine, Samuli and Lehtinen, Jaakko},
  booktitle = {Proceedings of the Sixth International Conference on Learning Representations},
  year      = {2018}
}

@inproceedings{cao2018vggface2,
  title     = {{VGGFace2}: A Dataset for Recognising Faces across Pose and Age},
  author    = {Cao, Qiong and Shen, Li and Xie, Weidi and Parkhi, Omkar M. and Zisserman, Andrew},
  booktitle = {Proceedings of the 13th IEEE International Conference on Automatic Face \& Gesture Recognition},
  pages     = {67--74},
  year      = {2018},
  doi       = {10.1109/FG.2018.00020}
}

@inproceedings{chen2024pixartalpha,
  title     = {{PixArt}-$\alpha$: Fast Training of Diffusion Transformer for Photorealistic Text-to-Image Synthesis},
  author    = {Chen, Junsong and Yu, Jincheng and Ge, Chongjian and Yao, Lewei and Xie, Enze and Wang, Zhongdao and Kwok, James and Luo, Ping and Lu, Huchuan and Li, Zhenguo},
  booktitle = {Proceedings of the Twelfth International Conference on Learning Representations},
  pages     = {57611--57640},
  year      = {2024}
}

@misc{blackforestlabs2026flux2kleinbase4b,
  title        = {{FLUX.2 klein 4B Base}},
  author       = {{Black Forest Labs}},
  year         = {2026},
  month        = jan,
  howpublished = {Hugging Face model card},
  url          = {https://huggingface.co/black-forest-labs/FLUX.2-klein-base-4B},
  urldate      = {2026-08-04}
}

@inproceedings{kim2025seg4diff,
  title     = {Seg4Diff: Unveiling Open-Vocabulary Semantic Segmentation in Text-to-Image Diffusion Transformers},
  author    = {Kim, Chaehyun and Shin, Heeseong and Hong, Eunbeen and Yoon, Heeji and Arnab, Anurag and Seo, Paul Hongsuck and Hong, Sunghwan and Kim, Seungryong},
  booktitle = {Proceedings of the Thirty-Ninth Conference on Neural Information Processing Systems},
  year      = {2025}
}

@inproceedings{rombach2022high,
  title={High-resolution image synthesis with latent diffusion models},
  author={Rombach, Robin and Blattmann, Andreas and Lorenz, Dominik and Esser, Patrick and Ommer, Bj{\"o}rn},
  booktitle={Proceedings of the IEEE/CVF Conference on Computer Vision and Pattern Recognition},
  pages={10674--10685},
  year={2022},
  organization={ieee}
}

@misc{stabilityai2024sd35medium,
  title        = {{Stable Diffusion 3.5 Medium}},
  author       = {{Stability AI}},
  year         = {2024},
  month        = oct,
  howpublished = {Hugging Face model card},
  url          = {https://huggingface.co/stabilityai/stable-diffusion-3.5-medium},
  urldate      = {2026-08-04}
}

@inproceedings{esser2024scaling,
  title={Scaling rectified flow transformers for high-resolution image synthesis},
  author={Esser, Patrick and Kulal, Sumith and Blattmann, Andreas and Entezari, Rahim and M{\"u}ller, Jonas and Saini, Harry and Levi, Yam and Lorenz, Dominik and Sauer, Axel and Boesel, Frederic and Podell, Dustin and Dockhorn, Tim and English, Zion and Rombach, Robin},
  booktitle={Proceedings of the International Conference on Machine Learning},
  year = {2024}
}

@inproceedings{ruiz2023dreambooth,
  title     = {{DreamBooth}: Fine Tuning Text-to-Image Diffusion Models for Subject-Driven Generation},
  author    = {Ruiz, Nataniel and Li, Yuanzhen and Jampani, Varun and Pritch, Yael and Rubinstein, Michael and Aberman, Kfir},
  booktitle = {Proceedings of the IEEE/CVF Conference on Computer Vision and Pattern Recognition},
  pages     = {22500--22510},
  year      = {2023}
}

@inproceedings{kumari2023customdiffusion,
  title     = {Multi-Concept Customization of Text-to-Image Diffusion},
  author    = {Kumari, Nupur and Zhang, Bingliang and Zhang, Richard and Shechtman, Eli and Zhu, Jun-Yan},
  booktitle = {Proceedings of the IEEE/CVF Conference on Computer Vision and Pattern Recognition},
  pages     = {1931--1941},
  year      = {2023}
}

@inproceedings{peebles2023dit,
  title     = {Scalable Diffusion Models with Transformers},
  author    = {Peebles, William and Xie, Saining},
  booktitle = {Proceedings of the IEEE/CVF International Conference on Computer Vision},
  pages     = {4195--4205},
  year      = {2023}
}

@inproceedings{zhang2025freecus,
  title     = {{FreeCus}: Free Lunch Subject-Driven Customization in Diffusion Transformers},
  author    = {Zhang, Yanbing and Wang, Zhe and Zhou, Qin and Yang, Mengping},
  booktitle = {Proceedings of the IEEE/CVF International Conference on Computer Vision},
  pages     = {15521--15531},
  year      = {2025}
}

@inproceedings{ronneberger2015unet,
  title     = {{U-Net}: Convolutional Networks for Biomedical Image Segmentation},
  author    = {Ronneberger, Olaf and Fischer, Philipp and Brox, Thomas},
  booktitle = {Proceedings of the 18th International Conference on Medical Image Computing and Computer-Assisted Intervention},
  series    = {Lecture Notes in Computer Science},
  volume    = {9351},
  pages     = {234--241},
  year      = {2015},
  doi       = {10.1007/978-3-319-24574-4_28}
}

@inproceedings{huang2021unlearnable,
  title     = {Unlearnable Examples: Making Personal Data Unexploitable},
  author    = {Huang, Hanxun and Ma, Xingjun and Erfani, Sarah Monazam and Bailey, James and Wang, Yisen},
  booktitle = {Proceedings of the Ninth International Conference on Learning Representations},
  year      = {2021}
}

@inproceedings{wang2026dune,
  title     = {Dual-branch Robust Unlearnable Examples},
  author    = {Wang, Xianlong and Zhang, Hangtao and Pan, Wenbo and Zhou, Ziqi and Jiang, Changsong and Zeng, Li and Jia, Xiaohua},
  booktitle = {Proceedings of the 43rd International Conference on Machine Learning},
  year      = {2026}
}

@inproceedings{cai2026fuse,
  title={FUSE: Full-spectrum Unlearnable Examples via Spectral Equalization},
  author={Cai, Jiale and Xu, Gezheng and Li, Zhihao and Fang, Ruiyi and Pu, Ruizhi and Wu, Di and Lao, Qicheng and Ling, Charles and Wang, Boyu},
  booktitle={Proceedings of the 43rd  International Conference on Machine Learning},
  year={2026}
}

@inproceedings{li2026versatile,
  title={Versatile transferable unlearnable example generator},
  author={Li, Zhihao and Cai, Jiale and Xu, Gezheng and Zheng, Hao and Li, Qiuyue and Zhou, Fan and Yang, Shichun and Ling, Charles and Wang, Boyu},
  booktitle={Proceedings of the Thirty-Ninth Conference on Neural Information Processing Systems},
  volume={38},
  pages={17495--17522},
  year={2025}
}

@inproceedings{ho2020ddpm,
  title     = {Denoising Diffusion Probabilistic Models},
  author    = {Ho, Jonathan and Jain, Ajay and Abbeel, Pieter},
  booktitle = {Proceedings of the 34th International Conference on Neural Information Processing Systems},
  pages     = {6840--6851},
  year      = {2020}
}

@inproceedings{lipman2023flowmatching,
  title     = {Flow Matching for Generative Modeling},
  author    = {Lipman, Yaron and Chen, Ricky T. Q. and Ben-Hamu, Heli and Nickel, Maximilian and Le, Matthew},
  booktitle = {Proceedings of the Eleventh International Conference on Learning Representations},
  year      = {2023}
}

@inproceedings{wang2024unlearnable,
  title={Unlearnable 3{D} point clouds: Class-wise transformation is all you need},
  author={Wang, Xianlong and Li, Minghui and Liu, Wei and Zhang, Hangtao and Hu, Shengshan and Zhang, Yechao and Zhou, Ziqi and Jin, Hai},
  booktitle={Proceedings of the Conference on Neural Information Processing Systems (NeurIPS'24)},
  volume={37},
  pages={99404--99432},
  year={2024}
}

@inproceedings{li2025detecting,
  title={Detecting and corrupting convolution-based unlearnable examples},
  author={Li, Minghui and Wang, Xianlong and Yu, Zhifei and Hu, Shengshan and Zhou, Ziqi and Zhang, Longling and Zhang, Leo Yu },
  booktitle={Proceedings of the   AAAI Conference on Artificial Intelligence (AAAI'25)},
  year={2025}
}

@inproceedings{hu2023pointcrt,
  title={PointCRT: Detecting backdoor in 3d point cloud via corruption robustness},
  author={Hu, Shengshan and Liu, Wei and Li, Minghui and Zhang, Yechao and Liu, Xiaogeng and Wang, Xianlong and Zhang, Leo Yu and Hou, Junhui},
  booktitle={Proceedings of the   ACM International Conference on Multimedia (ACM MM'23)},
  pages={666--675},
  year={2023}
}

@article{wang2024robot,
  title={Robot collapse: Supply chain backdoor attacks against VLM-based robotic manipulation},
  author={Xianlong Wang and Hewen Pan and Hangtao Zhang and Ziqi Zhou and Wenbo Pan and Minghui Li and Shengshan Hu and Leo Yu Zhang and Xiaohua Jia},
  journal={arXiv preprint arXiv:2411.11683},
  year={2024}
}

@inproceedings{wang2024eclipse,
  title={ECLIPSE: Expunging clean-label indiscriminate poisons via sparse diffusion purification},
  author={Wang, Xianlong and Hu, Shengshan and Zhang, Yechao and Zhou, Ziqi and Zhang, Leo Yu and Xu, Peng and Wan, Wei and Jin, Hai},
  booktitle={Proceedings of the   European Symposium on Research in Computer Security (ESORICS'24)},
  year={2024}
}
}




\end{document}